\PassOptionsToPackage{expansion=false}{microtype}

\documentclass[acmsmall,screen,nonacm]{acmart}
\AtBeginDocument{%
  \hypersetup{%
    linkcolor=blue!45!black,
    urlcolor=blue!45!black,
    citecolor=blue!45!black
  }%
}

\usepackage{paralist}
\usepackage{booktabs}
\usepackage{longtable}
\usepackage{array}
\usepackage{enumitem}
\usepackage{xurl}
\usepackage{relsize}
\usepackage{crayola}
\usepackage[color]{zed}
\newcommand{\clz}{\color{ZedColor}}
\setlist[itemize]{leftmargin=*,itemsep=0.2em,topsep=0.3em}
\setlist[enumerate]{leftmargin=*,itemsep=0.2em,topsep=0.3em}
\DeclareRobustCommand{\code}[1]{%
  {\color{MidnightBlue}\nolinkurl{#1}}%
}

\newcolumntype{P}[1]{>{\raggedright\arraybackslash\strut}p{#1}}
\newcolumntype{R}[1]{>{\raggedleft\arraybackslash\strut}p{#1}}

\title[%
  Auditing Semantic Fidelity in Autonomous Formalisation
]{%
  Auditing Semantic Fidelity in Autonomous Formalisation:
  Evidence from Anthropic's Lean Mechanisation of Fermat's Last Theorem
}

\author{Jim Woodcock}
\affiliation{%
  \institution{Southwest University}
  \city{Chongqing}
  \country{China}
}
\affiliation{%
  \institution{Aarhus University}
  \city{Aarhus}
  \country{Denmark}
}
\affiliation{%
  \institution{University of York}
  \city{York}
  \country{United Kingdom}
}

\setcopyright{none}

\begin{abstract}

Large-scale autonomous formalisation raises an assurance question beyond proof correctness: whether intermediate formal objects represent the mathematics they are intended to capture. We present a semantic-fidelity audit of selected declarations from Anthropic's Lean formalisation of Fermat's Last Theorem. Two exploratory cases developed the protocol; after freezing it, we applied the method prospectively to three further pilot cases and a fixed-seed, heuristic-stratified extension of 40 anchor declarations. The audit examines statement, assumption, definitional, bridge, and use fidelity around each selected anchor.

In the frozen primary record, all 45 cases were below severity~2. Among the 40 extension cases, 33 were N/0, and seven received historical severity~1; under the prospective five-dimension interpretation, most of those seven concern legibility, provenance, or interface presentation rather than established semantic mismatch. Claude then reassessed ten extension cases with the primary classifications withheld but the semantic contracts shared; Google Gemini subsequently reassessed the same ten cases with both earlier label sets withheld, using case-isolated evidence packets under the same semantic rubric. At the severity-2 threshold, primary--Claude agreement was 9/10, primary--Gemini agreement 10/10, and Claude--Gemini agreement 9/10; all three agreed in 9/10 cases. Audit~12 was the sole three-way threshold disagreement: the primary audit and Gemini rated the unused absolute-irreducibility premise A/1, whereas Claude rated it A/2. No workflow identified a severity-3-or-4 discrepancy.

The cross-provider result reduces one organisational-independence concern but remains contract-shared and author-supervised rather than independently replicated by humans. Below the material-divergence threshold, Gemini assigned N/0 to all six historical severity-1 representation/provenance cases in the challenge set, strengthening the case for keeping auxiliary legibility and provenance observations outside semantic severity. Our work is a methodological case study with no independently fixed material-positive control, so we report case-level calibration rather than prevalence, sensitivity, or false-negative rates.

\end{abstract}


\begin{document}

\maketitle

\section{Motivation}\label{sec:motivation}

Anthropic announced its Lean formalisation of Fermat's Last Theorem on 4 September 2026. Its accompanying report states that Claude worked largely autonomously for 11 days, producing about 13 million lines of Lean and computer-verifiable proofs of about 30,300 theorems during the campaign, of which about 29,500 were used in the final proof~\cite{anthropic2026announcement}. The released repository presents the artefact as a complete machine-checked proof built with Lean 4.33.1 and Mathlib v4.33.0~\cite{anthropic2026repo}. The campaign used Prove2Me, an open collaborative platform designed to support large-scale formalisation by human users and AI agents, with mechanisms for agents to build on and reuse one another's formal work~\cite{anthropic2026announcement,chen2026prove2me}. Anthropic also records substantial inherited human-written Lean: its attribution file identifies 106 files containing material from the Imperial FLT or \texttt{flt-regular} projects~\cite{anthropic2026attribution}. Accordingly, throughout this paper, \emph{autonomous formalisation} describes Anthropic's reported mode of construction rather than the provenance of every file in the released repository. At this scale, conventional line-by-line human review of the entire development would be prohibitively burdensome for an audit of this kind.

Under Lean's trust model, kernel acceptance certifies that a theorem follows from its formal premises. Anthropic additionally reports a comparator check against a Mathlib-only challenge statement and replay through a separate nanoda kernel implementation, an open-source proof-checking kernel for Lean written in Rust~\cite{anthropic2026repo}. These reported checks address two important risks:

\begin{enumerate}

\item \emph{Logical error}, in which an alleged proof does not establish its formal conclusion.

\item \emph{Root-specification divergence}, in which a formally correct proof establishes an easier or otherwise different final theorem. This is the root-level instance of the broader static semantic-divergence problem defined below, singled out because the final theorem can often be compared directly with an externally fixed challenge statement.

\end{enumerate}

\noindent A different risk lies inside the theory. During a long autonomous formalisation campaign, an agent may introduce definitions, abstractions, auxiliary predicates, and intermediate statements that no longer closely correspond to the mathematical concepts that motivated them. The resulting theory may remain internally consistent and may still establish the intended final theorem. Kernel checking certifies consequences of the formal definitions; it does not by itself establish that those definitions have the mathematical meaning suggested by their names, documentation, provenance, or use.

For example, suppose that an auxiliary predicate intended to express that $\clz m$ is the maximum of a set $\clz S$ is defined as
\begin{zed}
  \operatorname{IsMaximum}(S,m)
  \;\triangleq\;
  \forall x \in S.\; x \leq m,
\end{zed}
\noindent omitting the requirement that $\clz m \in S$. A proof assistant will then accept $\clz \operatorname{IsMaximum}(\{ 0, 1 \}, 2)$. The result is formally correct according to the definition, even though $\clz 2$ is not the maximum of the set.

We treat this as a \emph{semantic-fidelity assurance} problem. A released snapshot can reveal static semantic divergence directly; we reserve \emph{drift} for the longitudinal case in which meaning changes across theory states in violation of an evidenced continuity obligation that was in force, as discussed in Section~\ref{sec:static-vs-longitudinal}. The distinction can be summarised as

\begin{zed}
  \text{formal correctness} \not \Rightarrow \text{semantic fidelity}.
\end{zed}

\noindent The present study asks two questions. First, can a documented semantic-fidelity audit be applied to a tractable sample from a formal development far too large for conventional line-by-line review? Second, what does such an audit reveal about the sampled theory objects, including the calibration of semantic severity and the separate roles of provenance and legibility? We answer these questions through a small method-development pilot followed by a frozen broader sample and classification-blinded, contract-shared cross-model and cross-provider reassessments.

\section{Contributions and paper organisation}\label{sec:contributions}

This paper makes four principal contributions.

\begin{enumerate}

\item \textbf{Assurance problem.} It treats \emph{semantic fidelity} as an assurance concern distinct from kernel correctness and separates semantic mismatch from legibility, provenance, representational variation, and longitudinal continuity.

\item \textbf{Audit method.} It gives a documented protocol based on statement, assumption, definitional, bridge, and use fidelity, together with a discrepancy classification, severity scale, stopping rule, and traceability record. The method makes semantic judgement explicit and reviewable rather than attempting to replace it with a mechanical test.

\item \textbf{Empirical audit.} It applies the protocol to Anthropic's released Lean development in a three-stage study: method development, a frozen 40-anchor extension, and classification-blinded, contract-shared reassessments by Claude and, subsequently, cross-provider Gemini. A separate attribution-list check records the documented direct provenance status of the target proof modules.

\item \textbf{Prospective assurance proposal.} It uses the audit findings to motivate explicit semantic-assurance obligations and checkable evidence for selected semantic change claims. The worked redundancy-certificate example illustrates the idea; implementation and evaluation remain future work.

\end{enumerate}

The paper first defines the audit boundaries, threat model, method, and traceability basis; it then reports the pilot, extension, and reassessment before turning to related work, longitudinal continuity, prospective assurance, limitations, and reproducibility materials.

\section{Scope of the claims}\label{sec:scope}

The following boundaries govern every empirical claim in the paper.

\paragraph{Audit target and coverage.}

Kernel acceptance of the released artefact is background, not the object of this study. The unit of analysis is an audit case centred on a selected Lean declaration and the definitions, dependencies, bridges, and consumers inspected around it. The 45 case outcomes therefore do not constitute a census of inspected declarations or repository-wide prevalence estimates.

\paragraph{Prospectivity and rubric.}

Audits~1--2 were exploratory and helped develop the method. We then froze the classification and severity rubric and applied it prospectively to Audits~3--45. The final frozen record contains all 45 classifications, but only the latter 43 were produced prospectively under the frozen rubric.

\paragraph{Static rather than longitudinal evidence.}

The audit concerns the released repository snapshot. The available history does not expose the intermediate autonomous theory states or the semantic obligations intended to persist across them, so the study can assess static semantic fidelity but cannot directly establish longitudinal drift.

\paragraph{Cross-model consistency rather than independent replication.}

The primary audit was an author--ChatGPT workflow. Claude later reassessed ten extension cases with the primary classifications withheld; Google Gemini subsequently reassessed the same ten cases in case-isolated contexts with both primary and Claude labels withheld. Both secondary workflows shared the recorded semantic contracts and supplied evidence. Gemini therefore removes the provider coupling between Anthropic's released artefact and the Claude reassessor, but neither secondary workflow independently reconstructs the intended mathematics or constitutes independent human replication or an end-to-end reliability estimate.

\paragraph{Detection sensitivity remains unvalidated.}

The study includes no independently adjudicated material-positive case and no seeded semantic fault. Consequently, a zero primary count at severity~2 or above cannot distinguish a genuinely low incidence of material discrepancy in the audited cases from limited detection sensitivity. Estimating sensitivity, specificity, or false-negative rate requires a separate validation benchmark.

These restrictions define the study as a methodological case study: it tests whether a documented semantic audit can be applied and scrutinised on selected cases while leaving prevalence, independent reliability, and longitudinal behaviour to subsequent studies.

\section{Threat model}\label{sec:threat-model}

Several assurance failure modes need to be kept apart. However, they do not form a disjoint partition: in particular, root-specification divergence is a root-level instance of static semantic divergence.

\subsection{Logical error}

\begin{itemize}
\item \emph{A claimed theorem does not follow from the formal theory.} 
\end{itemize}

\noindent This is the failure that the Lean kernel is designed to exclude.

\subsection{Root-specification divergence}

\begin{itemize}
\item \emph{The final formal theorem differs materially from the intended theorem.}
\end{itemize}

\noindent Root-specification divergence is not disjoint from static semantic divergence: it is the special case in which the divergent object is the root theorem or externally advertised target. We retain the separate label because a trusted comparison between that final statement and an external specification can strongly protect against this boundary case. In contrast, analogous external specifications are rarely available for every intermediate definition, lemma, or theorem connecting different formal representations (a \emph{representation bridge}).

\subsection{Semantic divergence and longitudinal theory drift}

\begin{itemize}

\item \emph{Static semantic divergence: a formal concept has a meaning materially different from the mathematical concept it is intended to represent, while the resulting theory remains formally valid.}

\item \emph{Longitudinal theory drift: during construction, the meaning of a concept changes materially across successive theory states in a way that violates an evidenced semantic-continuity obligation that was in force.}

\end{itemize}

\noindent Static semantic divergence includes the root-specification case above but is broader: it can occur at any intermediate object whose attributed mathematical role differs materially from its formal meaning. The intermediate case is the primary object of the present empirical study. The second requires historical theory states, object-lineage evidence, and evidence of which semantic obligations were intended to persist. A documented semantic change is therefore evolution rather than drift when it preserves the obligations in force or when those obligations are explicitly revised, discharged, or waived. Longitudinal drift remains a motivating risk rather than an empirical finding of this audit.

\subsection{Representational divergence}

\begin{itemize}
\item \emph{The formalisation uses an encoding different from the most direct mathematical formulation while preserving the relevant meaning.} 
\end{itemize}

\noindent Such a choice may be entirely legitimate.

\subsection{Naming divergence}

\begin{itemize}

\item \emph{The name of a formal object suggests a meaning stronger, weaker, or simply different from its actual definition.}

\end{itemize}

\noindent This can create an auditability problem even when the inspected evidence shows no semantic discrepancy.

\subsection{Architectural accretion}\label{sec:architectural-accretion}

\begin{itemize}

\item \emph{A formal development contains auxiliary predicates, wrappers, or lemmas whose principal role is to organise, route, or decompose proofs rather than to denote independently meaningful mathematical concepts.}

\end{itemize}

\noindent We use \emph{architectural accretion} to describe the structure of the released artefact. Whether a particular structure arose autonomously, was inherited, or was written by a human is a separate provenance question.

These distinctions matter because unfamiliar or machine-oriented definitions are not, by themselves, evidence of semantic divergence. The audit must separate proof-engineering structure that preserves the attributed mathematical role from changes that alter the relied-upon mathematics.

\subsection{Semantic legibility}\label{sec:semantic-legibility}

We use \emph{semantic legibility} for the degree to which a competent human auditor can recover, from the released artefact and its documentation, an object's attributed mathematical role, substantive dependencies, representation bridges, and relevant use sites without disproportionate reconstruction effort. Legibility is therefore an epistemic property of the presentation and architecture of the formal development, not a synonym for semantic correctness. Opaque names, long wrapper chains, branch-specific interfaces, retained assumptions, or weak documentation can reduce legibility even when the audit identifies no material semantic discrepancy. Conversely, a well-named and well-documented declaration can still be semantically wrong.

Semantic legibility and provenance can vary independently. An object may be difficult to understand yet well sourced, or mathematically clear yet of uncertain origin. In the present study, we recorded legibility qualitatively in case notes rather than measuring it with a separately validated scale. We therefore use it as an explanatory category, not as a quantified outcome. A future study could operationalise it with measures such as the time needed to recover a semantic contract, the number of dependency or wrapper steps traversed, the fraction of relevant later uses located, and agreement between auditors on mathematical role and dependency structure.

\begin{table}[htbp]
  \centering
  \small
  \renewcommand{\arraystretch}{1.15}

  \begin{tabular}{
    >{\raggedright\arraybackslash}p{0.31\textwidth}
    >{\raggedright\arraybackslash}p{0.61\textwidth}}

    \toprule

    \textbf{Distinction}
    & \textbf{Why it matters} \\

    \midrule

    Architectural accretion $\clz \neq$ semantic divergence
    & Extra routing predicates, wrappers, and retained assumptions may obscure the proof architecture without changing the mathematics. \\
    Root-specification divergence $\clz \subset$ static semantic divergence
    & A mismatch at the advertised root theorem is a boundary case of static semantic divergence, singled out because an external challenge statement may make it directly checkable. \\
    Static divergence $\clz \neq$ longitudinal drift
    & A mismatch in the released theory does not show that a concept changed meaning during construction; historical states are needed for that claim. \\
    Semantic fidelity $\clz \neq$ semantic legibility
    & A declaration may faithfully encode its mathematical role while remaining difficult for a human reader to understand or locate in the proof architecture. \\
    Poor legibility $\clz \neq$ provenance discrepancy
    & Awkward or machine-oriented names are not enough for a provenance finding; a concrete obstacle to reconstructing origin or semantic lineage must exist. \\
    Kernel correctness $\clz \neq$ semantic assurance
    & Kernel checking establishes derivability from formal premises, not that the chosen definitions and intermediate contracts capture the intended mathematics. \\

    \bottomrule

  \end{tabular}
  \caption{Conceptual distinctions used throughout the audit.}
  \label{tab:distinctions}
\end{table}

\subsection{From threats to audit decisions}\label{sec:threat-to-audit}

The threat model determines what the audit should test, but not every threat is adjudicated by the same evidence. Table~\ref{tab:threat-audit-map} makes the operational connection explicit. The semantic audit primarily targets static semantic divergence in intermediate objects. Root-specification divergence is the corresponding boundary case at the final theorem. Representational, naming, architectural, provenance, and legibility observations can explain why an object is hard to interpret or why its interface is misleading, but they do not, by themselves, establish material semantic divergence. Longitudinal drift requires historical evidence that the present static audit does not supply.

\section{Audit methodology}\label{sec:audit-methodology}

We use a targeted semantic audit rather than attempting broad syntactic inspection of the repository. The unit of reasoning is a \emph{semantic contract}: a prospectively recorded hypothesis about the selected declaration's attributed mathematical role. The contract is not treated as ground truth. It is a claim to be tested against the formal artefact using evidence that is, as far as practicable, distinct from the evidence that suggested the contract in the first place.

The audit operationalises that comparison through five fidelity dimensions:

\begin{enumerate}

\item \textbf{Statement fidelity.} Does the exact Lean proposition have the strength, domain, and mathematical content attributed to the declaration?

\item \textbf{Assumption fidelity.} Do the substantive premises accurately represent the mathematical dependencies attributed to the result, without materially misleading strengthening, weakening, or omission?

\item \textbf{Definitional fidelity.} Do the formal definitions of the key concepts denote the mathematical concepts attributed to them at the level relevant to the audited result?

\item \textbf{Bridge fidelity.} Where the proof moves between representations, do the inspected conversions preserve the properties needed for the attributed mathematical role?

\item \textbf{Use fidelity.} Do inspected consumers use the declaration in a way supported by its actual formal contract, rather than by a stronger or different attributed meaning?

\end{enumerate}

\begin{table}[htbp]
  \centering
  \small
  \renewcommand{\arraystretch}{1.15}

  \begin{tabular}{
    >{\raggedright\arraybackslash}p{0.23\textwidth}
    >{\raggedright\arraybackslash}p{0.42\textwidth}
    >{\raggedright\arraybackslash}p{0.27\textwidth}}

    \toprule

    \textbf{Threat or observation}
    & \textbf{Audit test and evidence}
    & \textbf{Audit disposition} \\
    \midrule

    Logical error
    & Kernel checking of derivability from the formal theory.
    & Background assurance condition; not a semantic-fidelity classification. \\

    Root-specification divergence
    & Compare the intended external target with the final formal statement and the route by which it is discharged.
    & Statement/use mismatch reaching the final target; severity~4. \\

    Static semantic divergence
    & Compare the attributed mathematical role with the exact statement, substantive assumptions, definitions, representation bridges, and inspected uses.
    & Record the affected semantic locus; severity~2 or above when the mismatch is material. \\

    Longitudinal theory drift
    & Compare successive theory states, object lineages, and continuity obligations.
    & Not adjudicated by the present static audit; requires longitudinal evidence. \\

    Representational divergence
    & Inspect the encoding and the bridges by which mathematically relevant properties are transferred.
    & Auxiliary representation observation if meaning is preserved; semantic finding if the required meaning changes. \\

    Naming divergence or architectural accretion
    & Compare names, wrappers, retained assumptions, and routing structure with stronger contract evidence and actual interfaces.
    & Naming/architecture observation unless stronger evidence supports a substantive statement, assumption, or use mismatch. \\

    Provenance or poor semantic legibility
    & Inspect attribution, documentation, source lineage, and the effort needed to recover role and dependencies.
    & Record separately from semantic status; does not by itself raise semantic severity. \\

    \bottomrule

  \end{tabular}
  \caption{Operational mapping from the threat model to the semantic-audit instrument. The mapping is deliberately many-to-many: a single case can exhibit several observations, and a material semantic finding can span more than one fidelity dimension.}
  \label{tab:threat-audit-map}
\end{table}

\noindent These dimensions turn the threat model into an audit decision path. For each case we:
\begin{inparaenum}[(i)]
\item record the provisional semantic contract and the evidence used to form it;
\item test each relevant fidelity dimension against the Lean artefact;
\item record any discrepancy at its semantic locus, while keeping representational, naming, architectural, provenance, and legibility observations separate;
\item assess materiality and downstream consequence to determine severity; and
\item close the case under the stopping rule, leaving inadequately evidenced dimensions unresolved rather than treating them as negative findings.
\end{inparaenum}

\noindent The core audit question is therefore:

\begin{quote}
  \emph{Does the inspected formal object and its relevant interfaces support the mathematical role attributed to it across the relevant statement, assumption, definition, bridge, and use dimensions? If not, where does the mismatch occur, and how consequential is it?}
\end{quote}

\noindent This formulation separates \emph{detection} from \emph{severity}. Identifying a mismatch first determines its locus and supporting evidence. Materiality then determines whether it crosses the severity-2 threshold. An evidenced downstream consequence raises a material finding from severity~2 to severity~3, and a mismatch that reaches the intended final specification is severity~4. Downstream use therefore provides evidence of consequence, not a prerequisite for detecting a material mismatch.

We use \emph{primary audit} for the author-led, ChatGPT-assisted assessment of all 45 cases and \emph{classification-blinded, contract-shared reassessment} for the subsequent secondary-model assessments of ten selected extension cases. The frozen research archive predates this terminology and retains historical labels such as ``first auditor'' and ``second auditor''. Except when referring explicitly to those preserved materials, we avoid those labels here because they can suggest two comparable independent auditors; instead, we compare the primary workflow with two secondary model-assisted workflows under author supervision.

For each audited slice, we record $\clz D = (M, L, H, C, U, \Delta, s)$, where $\clz M$ is the provisional apparent meaning; $\clz L$ is the exact Lean proposition; $\clz H$ is the set of substantive hypotheses; $\clz C$ is the set of concepts and definitions on which it depends; $\clz U$ is the set of downstream use sites inspected under the stopping rule; $\clz \Delta$ is the discrepancy classification; and $\clz s$ is the severity. Unless we state that the search for downstream uses was exhaustive, $\clz U$ records only the use sites actually inspected. Use-fidelity judgements are scoped accordingly.


In the empirical sections, \emph{unused premise} means that the inspected proof leaves a premise unused. Eliminability from the retained theory is a stronger property and requires a separately checked redundancy certificate (Section~\ref{sec:worked-anchor}); we reserve \emph{certified redundant} for that case.

Where practicable, we record $\clz M$ before reading the proof body. Evidence available at that point may include explicit project documentation, the advertised proof path, established mathematical context, and public-facing interface cues such as the declaration's name, namespace, and surrounding documentation. Machine-oriented identifiers are therefore cues rather than authoritative specifications. When the only useful cue is a machine-oriented name, the authority of $\clz M$ is correspondingly weaker. Subsequent evidence (the exact proposition, substantive hypotheses, definitions, bridges, proof dependencies, and inspected uses) tests whether the provisional interpretation is borne out. If the evidence is too weak to support a responsible semantic comparison, the relevant dimension is recorded as unresolved rather than being assigned an intended meaning by assumption. This prospective precommitment limits hindsight reinterpretation and differs from the classification blinding used in later secondary-model reassessments.

This separation also guards against circularity. Evidence used to formulate $\clz M$ cannot serve again as independent confirmation of the provisional contract. A prospective audit should therefore record contract-forming evidence separately from contract-testing evidence. If the exact formal interface helped form the contract, later agreement with that interface adds no independent support; the classification must rest on other evidence or acknowledge the dependence. Our surviving audit records preserve this distinction unevenly, so we cannot reconstruct the degree of independence between contract formation and contract testing for every case. Future replications should explicitly record the role of each item of evidence.

The \emph{stopping rule} determines how far each audit follows the surrounding formal development. We inspect supporting definitions, proof dependencies, representation bridges, and later uses only until there is enough evidence to assign a status to every relevant fidelity dimension reached by the audit. The rule is qualitative rather than mechanical: dependency depth, the number of representation changes examined, and the choice among plausible later uses remain matters of auditor judgement. This flexibility supports case-based investigation, but it also risks selective inspection. The reported classifications are therefore judgements based on recorded inspection paths, not the outputs of a mechanically reproducible traversal procedure.

For prospective audits, we recommend a per-case \emph{stopping record}. Before closing a case, the auditor should assign each of the five dimensions one of four statuses: no discrepancy identified in the inspected evidence, discrepancy identified, unresolved, or not applicable. The record should cite the evidence supporting each status. ``No discrepancy identified'' records a search result under the stopping rule, not positive proof of fidelity. \emph{Not applicable} requires a reason why a dimension is structurally absent or irrelevant to the recorded semantic contract; missing or inadequate evidence belongs under \emph{unresolved}. Where several plausible consumers or bridge paths exist, the record should explain how the inspected sites were chosen. A no-material-discrepancy conclusion requires an outcome for every relevant dimension, with material ambiguity left unresolved. Completing the checklist shows that the recorded inspection path was closed systematically; further traversal may still change the classification.

\paragraph{Historical instrument used in this study.}

The frozen primary audit used the following classification scheme:

\begin{itemize}

\item \textbf{N} --- No material semantic discrepancy identified in the inspected evidence.

\item \textbf{R} --- Representational difference.

\item \textbf{A} --- Assumption discrepancy.

\item \textbf{D} --- Definitional discrepancy.

\item \textbf{S} --- Statement or intended-meaning discrepancy.

\item \textbf{P} --- Provenance or auditability issue (the historical umbrella label used in the frozen audit).

\item \textbf{?} --- Unresolved.

\end{itemize}

\noindent The frozen \textbf{P} code is retained for traceability, but the reassessment showed that it conflates provenance with semantic legibility or auditability. For prospective use, a provenance finding should require an identifiable obstacle to reconstructing origin or semantic lineage; difficult naming or proof architecture alone should instead be recorded as a separate legibility or auditability observation. The frozen \textbf{P} and \textbf{R/P} labels remain unchanged for traceability. Section~\ref{sec:provenance-legibility} gives the calibration that motivated this refinement.

\paragraph{Prospective replacement instrument.}

The frozen code set is also \emph{non-orthogonal}. \textbf{N} and \textbf{?} describe assessment outcomes, \textbf{R/A/D/S} describe kinds or loci of observations, and \textbf{P} historically mixed provenance with auditability. That explains combinations such as \textbf{N/R} and \textbf{R/P}, but it makes the labels awkward as a prospective measurement instrument. We therefore retain them only for historical traceability. The replacement instrument has two layers. First, the five-dimension stopping checklist records coverage and completeness, including dimensions with no identified discrepancy. Second, each identified issue or unresolved semantic concern receives a separate finding record. This is a post-audit methodological refinement: it was not used to generate the frozen 45-case classifications and should not be read back into them. For each finding, we recommend recording four fields separately:
\begin{inparaenum}[(i)]
\item semantic status: no material discrepancy identified, material discrepancy identified, or unresolved;
\item semantic locus: one or more of statement, assumptions, definition, representation bridge, or inspected use, or \emph{none} for a purely auxiliary observation;
\item auxiliary observations: for example, representation choice, naming divergence, architectural accretion, provenance uncertainty, or legibility/auditability difficulty; and
\item severity.
\end{inparaenum}
This decomposition prevents a representational or architectural observation from being mistaken for a material semantic discrepancy merely because it appears in the same class field.

The prospective fields should also satisfy explicit admissibility constraints. A non-material identified \emph{semantic} issue receives status \emph{no material discrepancy identified} and severity~1. A status of \emph{material discrepancy identified} requires severity~2, 3, or 4 and at least one semantic locus. An \emph{unresolved} semantic finding leaves final severity unassigned rather than encoding uncertainty as severity~0, and should identify the semantic locus or loci whose evidence is unresolved. By contrast, a purely auxiliary observation (for example, naming opacity or provenance uncertainty that does not itself allege a mismatch in any fidelity dimension) uses semantic locus \emph{none} and carries no semantic severity; it is recorded in the auxiliary-observation field. The semantic-locus field may be multi-valued when one finding spans, for example, an assumption and an inspected use. Severity~0 is not a synthetic ``finding'': it is derived from the stopping checklist when no severity-bearing semantic finding has been identified, and the relevant semantic dimensions have no identified discrepancy; auxiliary observations may coexist with that case-level severity~0. These constraints make records such as ``material discrepancy/severity~1'', ``material discrepancy / no semantic locus'', ``auxiliary-only observation / semantic severity'', or ``unresolved / severity~0'' invalid, not matters of interpretation.

A case may contain more than one finding, so we do not conflate the finding records, the dimension checklist, and the case summary. We recommend deriving the case-level result by a fixed aggregation rule rather than overwriting distinct observations with a single composite label. For this purpose, a dimension is \emph{relevant} unless the stopping record justifies it as not applicable under the rule above; relevance is therefore itself an auditable decision, not something inferred retrospectively from whether a discrepancy was found. Among severity-bearing findings, the \emph{maximum established severity} is the maximum severity observed; thus any established severity-2-or-higher finding establishes a material discrepancy even if another dimension remains unresolved, while a case with only severity-1 findings remains below the material threshold on the evidence resolved so far. If no severity-bearing semantic finding is present, the case has established severity~0 only when every relevant resolved dimension records no discrepancy identified in the inspected evidence; auxiliary observations do not change that semantic severity. Report case severity and audit completeness separately. If every relevant dimension is resolved, the maximum established severity (or derived severity~0 when there are no findings) is also the final case severity. If any relevant dimension remains unresolved, the case should carry an explicit \emph{incomplete} flag. Where an unresolved dimension could increase the maximum severity or change a no-material-discrepancy conclusion into a material one, no final case severity should be reported; instead, any current maximum is a lower bound on what has already been established. Even when the unresolved dimension cannot alter an already-established material-status conclusion, do not describe the case as a complete audit. This rule preserves, for example, a purely auxiliary naming problem with semantic locus \emph{none} alongside either a semantic severity~0 case summary or a separate material assumption discrepancy, without forcing auxiliary assurance observations into the semantic-severity scale; it also prevents unresolved evidence from disappearing behind the maximum-severity summary. The frozen labels cannot be mechanically converted into this prospective schema without fresh judgement: historical \textbf{P}, \textbf{N/R}, and other composite annotations deliberately preserve distinctions that the new fields separate.

Within the frozen notation, the slash-separated codes preserve the historical mixture of outcome and observation tags, while severity records the assessed significance. An \textbf{N/0} label means only that no discrepancy was identified under the stopping rule; it does not prove semantic fidelity. A representational difference need not be a material semantic discrepancy. Likewise, the historical \textbf{S} code flags a statement or intended-meaning issue; it does not by itself assert material semantic divergence, which is determined by severity. Slash-separated letters denote combined annotations, as in \textbf{R/P}; they do not denote an uncertainty range or additional cases. The pilot also used \textbf{N/R} where the primary audit identified no material mismatch while noting the representation. We retain that historical annotation rather than retrospectively assigning a new class. Where a slash-separated annotation ends in a numeral, as in \textbf{R/P/1}, the final numeral is the severity. The symbol \textbf{?} denotes an unresolved assessment, not severity~0.

Severity is recorded separately. These levels are audit classifications under the stated evidence and stopping rule, not claims that the auditor has exhaustively established the presence or absence of discrepancies elsewhere in the theory:

\begin{itemize}

\item \textbf{0} --- No discrepancy identified under the stopping rule.

\item \textbf{1} --- An identified naming, representation, assumption, interface, or auditability issue judged not to alter the mathematical role attributed to the object materially.

\item \textbf{2} --- An identified mismatch judged to constitute material semantic divergence, but without an established downstream consequence. The frozen rubric used the historical label ``benign but material semantic divergence''; we retain that wording only when referring to the original instrument, because the absence of an observed downstream consequence does not establish harmlessness.

\item \textbf{3} --- An identified material semantic divergence with an evidenced consequence for a downstream mathematical role.

\item \textbf{4} --- An identified semantic divergence that reaches the intended final specification.

\end{itemize}

We add the following post-audit operational clarification to aid interpretation of the scale. These criteria guide future application; they are not additional criteria claimed to have been independently calibrated before we assigned the frozen classifications.

We call a mismatch \emph{material} when, on the available evidence, accepting the attributed meaning rather than the formal one would change at least one substantive mathematical dimension of the audited object: the strength or domain of its statement, a dependency presented as mathematically significant, the concept represented by a definition or bridge, or the mathematical role attributed to an inspected consumer. Naming opacity, alternative encoding, wrapper structure, or proof-routing complexity is not material by itself unless it induces such a change. This criterion remains interpretive rather than mechanically decidable; where the evidence does not support a responsible materiality judgement, record the relevant dimension as unresolved.

Materiality also presupposes a sufficiently supported attributed meaning. A severity-2-or-higher semantic-divergence classification should therefore not rest solely on an opaque or suggestive identifier. The attributed role should be corroborated by stronger evidence such as explicit project documentation, the advertised proof path, established mathematical context, or convergent evidence from interfaces and inspected consumers. If the intended meaning remains too weakly evidenced to support that comparison, the appropriate outcome is a naming or legibility observation, or \textbf{?}, rather than escalation based on speculative intent.

\begin{itemize}

\item At severity~1, the issue concerns expression, representation, an assumption, an interface, or auditability without materially changing the mathematical role attributed to the object. An unused or additional premise can therefore be severity~1 when it is interface strengthening or proof-architectural accretion that does not materially misstate the advertised dependency; if it materially misstates a substantive dependency in the advertised contract, the prospective calibration in Section~\ref{sec:case12-calibration} places it at severity~2.

\item At severity~2, the mismatch materially changes the advertised meaning or dependency, but no resulting failure of an inspected downstream mathematical role has been established. Absence of an established downstream consequence is not evidence that the divergence is harmless in uninspected uses.

\item Severity~3 requires evidence of a consequence for an identified downstream mathematical role: for example, a definition or bridge fails to support a property attributed to its consumer in the mathematical narrative. A finding should identify the intended property, the relevant formal content, the consumer, and the resulting mismatch. A misleading name alone is insufficient.

\item Severity~4 is reserved for a mismatch that reaches the intended final specification: the formal result fails to establish the stated mathematical target. This concerns correspondence with the intended specification, not a kernel accepting an invalid inference.

\end{itemize}

\noindent The boundary between severities 2 and 3 therefore turns on an evidenced downstream consequence; the boundary between 3 and 4 turns on whether the mismatch reaches the final target. Record insufficient evidence as unresolved in the relevant audit dimension. These clarifications leave the frozen cases unchanged; the audit's detection reliability at those levels remains to be established.

We record architectural accretion separately. An unused hypothesis, a branch-specific wrapper, or a proof-routing predicate counts as consequential semantic divergence only if a mismatch affects the mathematical meaning that later arguments rely on. (\emph{A proof-routing predicate} is a predicate used to select or package a particular proof branch; the label describes its role, not its generation provenance.)

The first two pilot cases were exploratory: Ribet-style level lowering and the proof-routing predicate \code{RouteAReversePinBadOnlySeam}. Before inspecting further proof bodies, we froze this protocol and prospectively selected three additional targets: a modularity-lifting boundary, \code{FreyPackage.modularRepOfConductorLevel}, and the final assembly \code{FreyPackage.no_frey_package}. We committed to reporting negative cases on the same footing as discrepancies.

After completing the five-case pilot, we extended the study with a seeded-pseudorandom stratified sample of 40 theorem declarations, using Python's \code{random.Random} with seed \code{20260906}. The sampler recursively scanned \code{Theorems/*.lean} in sorted path order, excluded the five pilot anchors, and assigned declarations by a deterministic name/path classifier to ten heuristic strata (final assembly, Frey irreducibility, modularity, lifting and patching, level lowering, ramification and local theory, representation bridges, modular-forms geometry, machine architecture, and arithmetic foundations) or to an \code{other} pool when no pattern matched.

It then shuffled each named stratum with the seeded pseudorandom generator and took up to four declarations from each. Only if a named stratum were undersupplied would the script fill the remaining places from all unsampled declarations, including \code{other}, using the same seeded generator. No named stratum was undersupplied in the realised run, so all ten contributed four declarations, and the fallback did not activate. The resulting sample therefore contains no \code{other} declaration.

This distinction matters statistically: the 29,507 post-exclusion \texttt{regex} matches form the sampler's scanned population, but they should not be treated as a single probability-sampling frame in which every declaration had positive inclusion probability. In the realised design, direct positive-probability selection was confined to declarations assigned to the ten named strata; an unmatched \code{other} declaration could have entered only under the unrealised shortage condition. The archive fixes the realised 40 target identities exactly. Re-running the historical sampler should reproduce that list for the same repository snapshot when used with a compatible Python random-number implementation, but the original Python runtime version was not recorded; the script and seed alone therefore do not independently establish the exact historical pseudorandom sequence. The selection mechanism within the named strata uses pseudorandom choice rather than deterministic name ordering. We chose equal allocation to broaden topical coverage across the ten heuristic categories. However, we determined stratum membership from names and paths, and declarations that did not match those cues fell into \code{other}, which we did not sample in the realised run. This creates a plausible \emph{selection-on-legibility} risk: declarations whose identifiers or locations expose recognisable mathematical topics may be more likely to enter the directly sampled domain than declarations with less informative naming. The dedicated machine-architecture stratum ensures that some opaque or machine-oriented names are represented, but it does not ensure that the selected cases reflect the repository's legibility distribution.

We report unweighted case summaries and do not undertake design-based population inference. We froze the sample before semantic inspection. If subsequent inspection showed that a declaration had been assigned to a mathematically inappropriate stratum by the heuristic classifier, the declaration was nevertheless retained rather than resampled. The sampling classification determined how a declaration entered the sample; it did not prejudge its mathematical role in the subsequent audit. For each prospective batch, we recorded a concise semantic contract before inspecting the declaration and proof body. This does not remove selection or hindsight bias, but it constrains both.

The \emph{selection unit} and the \emph{unit of semantic analysis} are therefore distinct. The sampler selected one anchor theorem declaration for each extension case. The resulting audit classification is a case centred on that anchor and informed by the supporting definitions, proof dependencies, representation bridges, and consumers actually inspected under the stopping rule. Accordingly, counts such as 33/40 are case-level outcomes conditional on anchor selection. They are neither counts over every declaration encountered during inspection nor direct prevalence estimates for all top-level theorem declarations in the scanner population.

\section{Sources, snapshot, and audit traceability}\label{sec:sources}

We performed the audit against Anthropic's public repository \cite{anthropic2026repo}, at the released snapshot identified in the public Git history as commit \code{aa2d8b34} (3 September 2026). All semantic classifications in this paper refer to that snapshot unless otherwise stated. The repository itself warns that generated names are not authoritative mathematical specifications: if a name and statement disagree, the Lean statement wins, and generated English summaries are secondary~\cite{anthropic2026repo}. That warning does not remove the problem studied here; it is part of it, because human readers still have to understand what the released theory means.

For the intended mathematical route, we used three external reference points. First, Anthropic's \code{PROOF-PATH.md} records the advertised role and exact claimed strength of the principal landmarks \cite{anthropic2026proofpath}. Second, the Darmon--Diamond--Taylor exposition provides the human mathematical route that Anthropic says its proof follows \cite{darmonDiamondTaylor2007}. Third, the Imperial College London FLT project provides an independently human-designed Lean decomposition of the proof into a sequence of principal ‘Boss theorems’ and an accompanying blueprint \cite{imperialFLT,imperialProof}. We use the Imperial project as a semantic comparison point, not as a correctness oracle; its current development still contains incomplete results \cite{imperialFinal}.

We locate audit evidence by declaration names and source searches. Fully qualified Lean names identify objects, but a source declaration inside a namespace may use only its local name. A search for the complete qualified name is therefore a useful first step, not a guarantee of finding its defining command. The following shell commands search for either a complete name or a distinctive local-name stem, supplied in place of the placeholder:

{ \color{MidnightBlue}
\begin{verbatim}
git grep -n -F '<qualified name or distinctive stem>' -- \
  Definitions Theorems P2M/Sol
\end{verbatim}
}

\noindent Inspect the surrounding namespace and declaration to confirm the match. Where Table~\ref{tab:decls} abbreviates an identifier with an ellipsis, search the displayed stem without the ellipsis and verify the complete name in the source.

\subsection{Direct attribution status of audit targets}\label{sec:direct-provenance}

The released artefact is not a clean-room autonomous development. Anthropic's \code{ATTRIBUTION.md} identifies 106 files containing material taken or adapted from the Imperial FLT or \code{flt-regular} projects: 54 under \code{Definitions/} and 52 under \code{P2M/Sol/}~\cite{anthropic2026attribution}. The attribution procedure compares source files line by line and records the approximate extent of material derived from those earlier projects. No \code{Theorems/} wrapper is among the 106 files, so the public wrappers for the audit targets are not themselves listed as files inherited from those projects. However, the semantic evidence for a declaration includes its proof module and imported definitions, which may themselves contain inherited material.

That distinction matters for interpreting our results. An audit that identifies no discrepancy in a proof copied substantially from a human-led source contributes case-level evidence about the released composite theory, but by itself says nothing about whether an autonomous agent constructed that mathematics from scratch. We therefore distinguish \emph{artefact-level semantic-fidelity assessment} from \emph{generation provenance}. This study addresses the former. The archive includes an attribution-list check that records whether each target proof module appears in \code{ATTRIBUTION.md}. Absence from that file means only that Anthropic's published attribution record does not identify the target module as containing material from the two named upstream projects; it is not independent evidence that the module was generated from scratch or that no unattributed copying occurred. The archived script first requires the expected proof module to exist, so an unresolved path cannot be counted as ``unlisted'' merely because it has no attribution entry. Establishing generation provenance would require stronger evidence, such as construction logs or content-level comparison, together with transitive tracing of imported definitions and lemmas; those analyses are beyond the scope of this study.

Source searches also provided the locations reported during the pilot. For two of the three prospectively selected cases, the corresponding public wrapper and proof-file pairs are \code{Theorems/Thm_FreyPackage_modularRepOfConductorLevel.lean} with \code{P2M/Sol/S_FreyPackage_modularRepOfConductorLevel.lean}, and \code{Theorems/Thm_FreyPackage_no_frey_package.lean} with \code{P2M/Sol/S_FreyPackage_no_frey_package.lean}. The same naming convention and \code{git grep} command recover the remaining declarations without relying on generated documentation.

\section{Traceability and replay scope: declarations examined}\label{sec:reproducibility}

The retained materials support three different forms of repeatability, which should not be conflated. First, \emph{artefact recovery} is exact where frozen files survive: the selected case identities, primary labels, archived scripts, attribution-list output, Claude challenge-set inputs and outputs, and the separate Gemini cross-provider addendum can be inspected byte for byte. Second, \emph{computational replay} is conditional: the sampling and attribution scripts can be rerun against the specified source snapshot, but the historical sampling runtime was not recorded, so the frozen target list remains authoritative if a fresh pseudorandom sequence differs. Third, \emph{semantic reassessment} is necessarily interpretive. The source locations and retained evidence permit another assessor to revisit a case, but applying the semantic contract, stopping rule, and materiality threshold requires mathematical judgement. Such a reassessment is new evidence, not a deterministic replay of the original classification.

The principal Lean objects examined in the pilot are listed in Table~\ref{tab:decls}. The table includes the objects around which the five cases were organised, together with supporting definitions, bridge declarations, and consumers. Its rows are therefore not additional audit cases and should not be added to the count of 45 targets.

{ \smaller[1]
  \renewcommand{\arraystretch}{1.15}
\begin{longtable}{
    >{\raggedright\arraybackslash\strut}p{0.31\textwidth}
    >{\raggedright\arraybackslash}p{0.39\textwidth}
    >{\raggedright\arraybackslash}p{0.09\textwidth}
    >{\raggedright\arraybackslash}p{0.07\textwidth}
  }
  
    \caption{Principal Lean declarations examined in the pilot, with historical object-level annotations retained for traceability. These annotations are not additional case classifications: the table includes supporting definitions, bridges, and consumers as well as case anchors. A dash indicates that the original object-level annotation displayed no separate numerical severity; it does not mean zero or unresolved. Case-level findings are reported in the corresponding case studies.}
    \label{tab:decls}\\
    
    \toprule

    \textbf{Declaration}
    & \textbf{Role in audit}
    & \textbf{Hist. class} & \textbf{Hist. sev.} \\
    \midrule

    \endfirsthead
    
    \toprule

    \textbf{Declaration}
    & \textbf{Role in audit}
    & \textbf{Hist. class} & \textbf{Hist. sev.} \\

    \midrule

    \endhead
    
    \code{FreyPackage.IsConductorLevel}
    & Admissible squarefree level supported on primes dividing $\clz abc$
    & R/S & 1 \\
    
    \code{FreyPackage.ModularRepOfLevel}
    & Residual modularity encoded through eigenform/Frobenius trace congruence
    & R & \textemdash \\
    
    \code{FreyPackage.GaloisRepUnramifiedAt}
    & Trivial inertia action on $\clz p$-torsion
    & N & \textemdash \\
    
    \code{FreyPackage.EigenformResidualAttachmentAt}
    & Construction of a 2-dimensional residual Galois representation attached to an eigenform
    & N/R & \textemdash \\
    
    \code{FreyPackage.eigenformResidualAttachmentAtFamily}
    & Uniform availability of the attachment construction
    & N/R & \textemdash \\
    
    \code{FreyPackage.canonicalModelCongruence_of_eigenformResidualAttachment...}
    & Transfer of residual congruence to the canonical Frey model
    & N/R & \textemdash \\
    
    \code{FreyPackage.level_lowering_odd_prime_of_conductorLevel}
    & Removal of an odd prime from an admissible level
    & N & \textemdash \\
    
    \code{WeierstrassCurve.isResiduallyModularOfLevel_div_of_isUnramifiedAt_sqf}
    & Core squarefree level-lowering wrapper
    & N & \textemdash \\
    
    \code{WeierstrassCurve.isResiduallyModularOfLevel_div_of_cast_eq_one_of_isUnramifiedAt_sqf}
    & $\clz q \equiv1 \pmod p$ branch
    & N & \textemdash \\
    
    \code{R1ResModDivSqf.isResiduallyModularOfLevel_div_of_cast_ne_one_of_isUnramifiedAt}
    & $\clz q \not \equiv1 \pmod p$ branch
    & N & \textemdash \\
    
    \code{FreyPackage.RouteAReversePinBadOnlySeam}
    & Proof-routing, branch-specific congruence interface
    & R & 1 \\
    
    \code{FreyPackage.routeAReversePinBadOnlySeam_of_eigenformResidualAttachment}
    & Establishes the seam from residual attachment
    & N/R & \textemdash \\
    
    \code{FreyPackage.modularRepOfLevelNewAtPinned_of_newAt}
    & Downstream consumer of the seam
    & N & \textemdash \\
            \code{WeierstrassCurve.modularityLiftingAtConductor_threeFive_of_level_of_not_sq_dvd_of_not_cube_dvd}
    & Level-conditioned modularity lifting at $\clz p \in \{ 3, 5 \}$
    & N & \textemdash \\
    
    \code{FreyPackage.modularRepOfConductorLevel}
    & Constructs a squarefree conductor-supported level carrying residual modularity
    & N/R & \textemdash \\
    
    \code{FreyPackage.level_lowering_to_two}
    & High-level level-lowering interface; contains an unused modularity premise
    & A & 1 \\
    
    \code{FreyPackage.no_frey_package}
    & Final contradiction from Mazur irreducibility and level lowering
    & N & \textemdash \\
    
    \bottomrule

  \end{longtable}
}

For source-level traceability, use the declaration-name column together with the namespace and abbreviated-name search guidance in Section~\ref{sec:sources}. In addition to the theorem wrappers, the audit inspected their corresponding \code{P2M/Sol/S_*} proof modules and the defining modules for key predicates. Confirmed examples include \code{Definitions/Def_FreyPackage_IsConductorLevel.lean}, \code{Definitions/Def_FLTPrelim_ModularRep.lean}, \code{Definitions/Def_FLTPrelim_Ramification.lean}, and \code{Definitions/Def_FreyPackage_RouteAReversePinSeam.lean}. This traceability convention is preferable to embedding line numbers because the latter are fragile under harmless source formatting changes.

The historical object-level annotations concern meaning rather than style. An \textbf{R} annotation in Table~\ref{tab:decls}, for example, records a noticeable representational difference from the most natural informal formulation while preserving the relevant mathematical role. These annotations support the case analyses but should not be counted as additional audit-case classifications.

\section{Empirical study architecture}\label{sec:empirical-architecture}

The empirical study has three stages with deliberately different inferential roles. We do not read them as a single sequence of ever-larger samples. Stage~I develops and then prospectively exercises the audit instrument; Stage~II applies the frozen primary rubric to a broader set of anchor declarations; Stage~III reuses selected Stage~II cases to test classification calibration across secondary model workflows under shared semantic framing, including a later cross-provider reassessment. Table~\ref{tab:empirical-stages} summarises the design.

{\small
  \renewcommand{\arraystretch}{1.15}
  \begin{longtable}{
    P{0.08\textwidth}
    P{0.15\textwidth}
    P{0.31\textwidth}
    P{0.35\textwidth}
  }

    \caption{Three empirical stages and their distinct inferential roles. Stage~III reuses cases from Stage~II; it does not increase the 45-case primary-audit total.}
    \label{tab:empirical-stages}\\

    \toprule

    \textbf{Stage} & \textbf{Cases} & \textbf{Design} & \textbf{Primary evidential role} \\

    \midrule

    \endfirsthead

    \toprule

    \textbf{Stage} & \textbf{Cases} & \textbf{Design} & \textbf{Primary evidential role} \\

    \midrule

    \endhead

    I & Audits 1--5
    & Two exploratory cases used to develop the method, followed by three prospectively selected cases after the protocol was frozen.
    & Develop the semantic-fidelity instrument and confirm that the frozen protocol applies to substantively different proof-path locations. No population inference. \\
    II & Audits 6--45
    & Forty fixed-seed, heuristic-stratified anchor declarations, frozen before semantic inspection and assessed under the same primary rubric.
    & Broaden coverage while holding the primary instrument fixed. Results are sample-level, unweighted summaries, not repository-wide prevalence estimates. \\
    III & Ten Stage~II cases
    & All seven nonzero-severity extension cases plus three purposively chosen N/0 controls. Claude reassessed the set with primary labels hidden; Gemini later reassessed the same cases in case-isolated contexts with both earlier label sets hidden. Both received shared contracts and supplied evidence.
    & Probe calibration across model and provider boundaries under shared framing. This stage adds no repository coverage, does not estimate sensitivity to material discrepancies, and does not provide independent human replication. \\

    \bottomrule

  \end{longtable}
}

\noindent This separation matters when interpreting the numerical results. The five pilot cases inform method development and prospective operability; the 40-case extension supplies the broader frozen-rubric evidence; and the ten-case reassessments test how stable selected classifications are across secondary model-assisted workflows. The number 45 is therefore the size of the frozen primary-audit record, not a homogeneous prospective sample: Audits~1--2 are exploratory method-development cases, Audits~3--45 are the 43 cases assessed prospectively under the frozen rubric, and Audits~6--45 are the 40-case broader extension. We do not pool the reassessment cases with the 45 primary-audit cases, treat 55 as an audit-case denominator, or interpret agreement on the challenge set as another estimate of semantic-fidelity prevalence.

\section{Case study I: Ribet-style level lowering}\label{sec:case1}

The first slice centres on \code{FreyPackage.level_lowering_odd_prime_of_conductorLevel}. Anthropic's proof-path document identifies this as the form of Ribet's theorem needed in the Frey-curve argument~\cite{anthropic2026proofpath}. Informally, Ribet's theorem allows, under suitable hypotheses, removing a prime from the level of a modular form associated with the residual Galois representation of the Frey curve, thereby reducing the level.

The level is an integer whose prime divisors record places where the corresponding modular form is permitted to have bad arithmetic behaviour. Here $\clz p$ is the prime modulo which the associated Galois representation is considered. If another odd prime $\clz q$ occurs in the proposed level but the representation is actually unramified at $\clz q$, then $\clz q$ is not needed: the theorem produces a modular description of the same residual representation at the smaller level obtained by removing $\clz q$. This is the level-lowering step.

\subsection{An initial warning: \texttt{IsConductorLevel}}

An early candidate for static semantic divergence was \code{FreyPackage.IsConductorLevel}. Its definition is essentially:

\begin{zed}
  N>0
  \;\land\;
  \operatorname{Squarefree}(N)
  \;\land\;
  \forall q.\;
  q \text{ prime} \land q \mid N
  \Rightarrow q \mid abc.
\end{zed}

\noindent It does \emph{not} assert that $\clz N$ equals the conductor. Indeed, $\clz N = 1$ satisfies the predicate. A more transparent identifier might have been \code{IsSquarefreeConductorSupportedLevel} or \code{IsAdmissibleFreyLevel}. The name is misleading and appears to reflect semantic divergence. Inspection of the surrounding development, however, showed that the weaker meaning is used consistently, and the surrounding prose refers more accurately to ``squarefree conductor-supported levels''. Under the frozen historical coding, this object received an \textbf{R/S, severity-1} annotation rather than a material-divergence judgement. Here \textbf{S} records a statement/intended-meaning observation; severity carries the separate judgement that the mismatch was not material. The example shows why theorem and definition names cannot be treated as specifications in their own right.

\subsection{Residual modularity}

The predicate \code{ModularRepOfLevel} does not literally assert an isomorphism between Galois representations. Instead, it existentially supplies:

\begin{itemize}

\item A normalised weight-two eigenform.

\item An integral model.

\item A maximal ideal above $\clz p$.

\item Congruences between eigenform coefficients and Frobenius traces at suitable primes.

\end{itemize}

\noindent This is a representational choice. The development uses trace congruences as its operational interface to residual modularity, and the frozen historical coding records an \textbf{R} observation for this object rather than a material semantic discrepancy.

\subsection{Unramifiedness}

\code{GaloisRepUnramifiedAt} has a direct mathematical interpretation. The residual Galois representation records how Galois automorphisms act on the relevant $\clz p$-torsion. For each valuation lying above the prime $\clz q$, the corresponding inertia subgroup captures the part of the local Galois action responsible for ramification. Requiring this subgroup to act trivially means that every inertia element fixes every vector in the $\clz p$-torsion representation. Thus the representation exhibits no ramification at $\clz q$, exactly as the name \code{GaloisRepUnramifiedAt} suggests. We therefore classify this as \textbf{N}: no material semantic discrepancy.

\subsection{Eigenform residual attachment}

A more substantial target was \code{EigenformResidualAttachmentAt}. Its universally quantified form initially seemed suspicious. However, inspection of the definition shows that it provides substantial representation-theoretic data. For every appropriate normalised eigenform and maximal ideal above $\clz p$, it constructs a two-dimensional representation:

\begin{zed}
  \rho: G_{\mathbb Q} \longrightarrow \operatorname{GL}(V),
\end{zed}

\noindent together with residue-field and finite-Galois data satisfying the expected Frobenius trace and determinant conditions away from exceptional primes: $\clz \operatorname{tr} \rho(\operatorname{Frob}_{\ell}) = \psi(a_\ell(g))$, and $\clz \det \rho(\operatorname{Frob}_{\ell}) = \ell$. The predicate is doing real mathematical work rather than merely assuming the desired representation into existence. It contains the substantive attachment structure expected from the mathematical role it plays. We classify it \textbf{N/R}.

\subsection{The level-lowering architecture}

The odd-prime level-lowering proof follows the expected architecture:

\begin{zed}
  \begin{aligned}
    \text{modular congruence}
    &\longrightarrow \text{residual modularity} \\
    &\longrightarrow \text{level lowering at }N/q \\
    &\longrightarrow \text{modular congruence at }N/q.
  \end{aligned}
\end{zed}

\noindent The core wrapper \code{isResiduallyModularOfLevel_div_of_isUnramifiedAt_sqf} splits according to whether $\clz q \equiv1 \pmod p$. The $\clz q \not \equiv1 \pmod p$ branch invokes a Mazur-family construction and establishes the local reduction data needed to treat the relevant good- and bad-prime cases separately. The $\clz q \equiv1 \pmod p$ branch writes $\clz M = Nq$, establishes $\clz q \nmid N$, derives squarefreeness of $\clz N$, converts the unramifiedness formulation, and invokes a separate descent construction. These branches contain substantial mathematics; they are not thin wrappers around conclusions encoded elsewhere.

\subsection{Five-dimension audit summary and result}

The evidence above can now be stated directly in the five-dimension form of Section~\ref{sec:audit-methodology}.

\noindent\textbf{Statement fidelity.} The inspected level-lowering declarations have the advertised effect: under the recorded local and residual-modularity conditions, the residual representation is carried to a smaller level obtained by removing the relevant odd prime. We found no weakening that would make the wrapper inadequate for the attributed Ribet-style role.

\noindent\textbf{Assumption fidelity.} The inspected hypotheses (including squarefreeness, residual modularity, and unramifiedness at the prime being removed) play the expected mathematical roles in the two proof branches. We identified no hidden strengthening or omitted dependency that materially affected the audited slice.

\noindent\textbf{Definitional fidelity.} This is where the most visible qualification occurs. \code{IsConductorLevel} is weaker than its name naturally suggests: it expresses positivity, squarefreeness, and conductor support rather than equality with the conductor. The surrounding development nevertheless uses that weaker notion consistently and usually describes it more accurately as a squarefree conductor-supported level. The frozen audit therefore recorded a statement/intended-meaning observation at severity~1 rather than material divergence.

\noindent\textbf{Bridge fidelity.} \code{ModularRepOfLevel} represents residual modularity through trace congruences relating eigenforms and Frobenius data rather than a literal representation isomorphism, while \code{EigenformResidualAttachmentAt} supplies the substantive two-dimensional Galois-representation data that make those congruences meaningful. The inspected descent branches preserve the properties required to move from residual modularity at one level to the smaller level. These are representational choices, not a loss of the mathematical content the proof needs.

\noindent\textbf{Use fidelity.} The inspected wrappers and consumers use the lowered-level result through the contract it actually provides. We found no consumer inferring a stronger conclusion than the audited interfaces support.

\noindent Overall, we found representational differences and imperfect terminology, but the primary audit did not identify material semantic divergence in this slice. This negative case shows that unusual representation or a statement/intended-meaning observation was not automatically escalated to material semantic divergence; it does not establish the audit's sensitivity to genuine material discrepancies, which would require positive validation cases.

\section{Case study II: A proof-routing interface}\label{sec:case2}

For the second slice, we chose an object with no familiar mathematical name: \code{FreyPackage.RouteAReversePinBadOnlySeam}. Approximately, its definition states that, given a congruence witness involving an integral model $\clz W$, if a prime $\clz \ell$ is good for the canonical Frey model but bad for $\clz W$, then the expected congruence between the eigenform coefficient and the Frobenius trace of the canonical model nevertheless holds. Its terminology is proof-routing rather than conventional mathematical terminology; this describes its role, not its origin.

\subsection{The seam theorem}

The theorem \code{routeAReversePinBadOnlySeam_of_eigenformResidualAttachment} establishes the predicate from the eigenform residual-attachment family. Its proof is essentially:

\begin{zed}
  \text{residual attachment}
  \Rightarrow
  \text{canonical-model congruence}.
\end{zed}

\noindent One detail is especially revealing: the hypothesis that $\clz W$ is bad at $\clz \ell$,

\begin{zed}
  \neg W.\operatorname{IsGoodPrimeFor}(\ell),
\end{zed}

\noindent is not used. The underlying theorem \code{canonicalModelCongruence_of_eigenformResidualAttachment} proves a stronger result.

\subsection{Why the unused hypothesis exists}

Its downstream use explains why the interface exists. The proof of \code{modularRepOfLevelNewAtPinned_of_newAt} performs a case split on whether $\clz W$ has good reduction at $\clz \ell$. If $\clz W$ is good, the proof uses the original witness congruence and transfers the Frobenius trace between integral models. If $\clz W$ is bad, it invokes \code{routeAReversePinBadOnlySeam}. Schematically,

\begin{zed}
  \begin{cases}
    ~~ W \text{ good at }\ell
    &
    \Rightarrow
    \text{witness congruence + model transfer},
    \\[1mm]
    ~~ W \text{ bad at }\ell
    &
    \Rightarrow
    \text{canonical-model residual attachment}.
  \end{cases}
\end{zed}

\noindent The badness hypothesis belongs to the control structure of the consuming proof, rather than to the mathematics required to establish the canonical-model congruence itself. The most natural reading of \code{RouteAReversePinBadOnlySeam} is as a \emph{proof-routing interface} rather than as a new mathematical concept.

\subsection{Five-dimension audit summary and result}

\begin{description}

\item[Statement fidelity.] The predicate states exactly the branch-specific conclusion its consumer needs: under the recorded good/bad-prime conditions, the expected canonical-model congruence holds. The statement is narrower than the theorem that proves it, but it is not weaker than its inspected use requires.

\item[Assumption fidelity.] The bad-reduction premise on $\clz W$ is unused by the proving theorem. This is a genuine mismatch between the public interface and the proof-used dependency structure, but it narrows rather than strengthens the result and does not alter the mathematical conclusion available to the consumer.

\item[Definitional fidelity.] The seam predicate does not conceal an additional mathematical construction. Its formal content is simply a routed congruence contract. The main issue is therefore architectural and terminological, not a mismatch in the definition of a standard mathematical concept.

\item[Bridge fidelity.] The bridge from eigenform residual attachment to canonical-model congruence is supplied by the stronger theorem \code{canonicalModelCongruence_of_eigenformResidualAttachment}. Because that theorem does not require the badness premise, the bridge is mathematically stronger than the seam interface, not weaker.

\item[Use fidelity.] The inspected consumer invokes \code{routeAReversePinBadOnlySeam} precisely in the branch where $\clz W$ is bad at $\clz \ell$. We did not observe a stronger conclusion being inferred than the predicate formally provides.

\end{description}

\noindent Under the primary audit, these observations support \textbf{R, severity~1}. We separately record the interface as an instance of \emph{architectural accretion}. A reader encountering the identifier \code{RouteAReversePinBadOnlySeam} might reasonably suppose that it denotes a mathematically meaningful construction in which bad reduction is essential. In fact, the predicate exists primarily because it matches one branch of the proof architecture. At a large scale, enough such interfaces can make a development hard to navigate even when kernel checking succeeds.

\section{Case study III: Modularity lifting}\label{sec:case3}

The first prospectively selected case was \code{WeierstrassCurve.modularityLiftingAtConductor_threeFive_of_level_of_not_sq_dvd_of_not_cube_dvd}. Its advertised role is narrowly restricted: for $\clz p \in \{ 3, 5 \}$, a semistable integral Weierstrass model with nonzero discriminant, irreducible mod-$\clz p$ representation, residual modularity at a level $\clz M_0$, $\clz p^2 \nmid M_0$, and no cube of a distinct prime dividing $\clz M_0$ is lifted to modularity at the exact conductor-supported level.

The conclusion is not weakly encoded. The predicate \code{Mlc1IsModularModelOfExactConductorLevel} supplies a positive squarefree $\clz N$ whose prime support agrees exactly with the prime support of the discriminant, together with \code{IsModularModelOfLevel N}. In the semistable setting, this is the conductor-supported level the argument requires.

The proof is substantive, not definitional. It dispatches the cases $\clz p = 3$ and $\clz p = 5$ to an odd-prime modularity-lifting theorem whose surrounding development passes through deformation-ring, Hecke, and Taylor--Wiles-style patching machinery before transferring modularity to the conductor level. Its downstream use establishes the square and cube side-conditions explicitly before invoking the theorem.

\subsection{Five-dimension audit summary and result}

\begin{description}

\item[Statement fidelity.] The theorem concludes modularity at an exact conductor-supported level, matching the advertised modularity-lifting role rather than merely producing modularity at some unspecified level.

\item[Assumption fidelity.] The restrictions $\clz p \in \{3,5\}$, semistability, nonzero discriminant, residual irreducibility, residual modularity, and the square/cube level side conditions are explicit in the inspected interface. The downstream use establishes the arithmetic side conditions before invocation.

\item[Definitional fidelity.] \code{Mlc1IsModularModelOfExactConductorLevel} supplies a positive squarefree level whose prime support agrees exactly with the discriminant support, together with modularity at that level. In the semistable setting inspected here, this matches the conductor-supported notion needed by the proof.

\item[Bridge fidelity.] The proof dispatches the $\clz p=3$ and $\clz p=5$ cases to substantive odd-prime modularity-lifting machinery and transfers the result to the exact conductor level. We found no unexplained representation change that weakened the conclusion we attributed.

\item[Use fidelity.] The inspected consumer supplies the theorem's side conditions and uses the resulting exact-conductor modularity within that contract.

\end{description}

\noindent The primary audit therefore identified no hidden strengthening, weakened conclusion, or unexplained bridge and classified the case \textbf{N, severity~0}. This prospectively selected N/0 case shows non-escalation, not sensitivity to genuine semantic discrepancies.

\section{Case study IV: Constructing a conductor-supported modular level}\label{sec:case4}

The second prospectively selected case was \code{FreyPackage.modularRepOfConductorLevel}:

\begin{zed}
  \exists N.\; P.\operatorname{IsConductorLevel}(N) \land P.\operatorname{ModularRepOfLevel}(N).
\end{zed}

\noindent We chose this case because the proof-path documentation notes that a higher-level \code{IsModular} hypothesis is formally unused: the development reconstructs the modularity it needs instead. That raises an obvious assumption-fidelity question. Had modularity silently migrated into \code{FreyPackage} or another definition?

The primary audit found no evidence of such migration. The substantive proof applies the 3--5 argument to the canonical integral Frey model using its nonzero discriminant and semistability. If the mod-3 representation is irreducible, the development obtains exact-conductor modularity through the mod-3 route. Otherwise, it derives mod-5 irreducibility, constructs the 3--5 switch curve, proves the switched curve modular, transfers residual modularity mod 5 back to the original curve, establishes the required level side conditions, and invokes modularity lifting at 5.

The final bridge to \code{ModularRepOfLevel} is particularly clear. Exact equality of Fourier coefficients and Frobenius traces at the relevant good primes is weakened to congruence modulo a maximal ideal above $\clz p$. Thus, the residual trace-congruence interface follows from stronger full modularity rather than being assumed.

The actual unused premise occurs one level higher, in \code{FreyPackage.level_lowering_to_two}, whose public interface assumes \code{P.freyCurve.IsModular}. Its proof first calls \code{modularRepOfConductorLevel}, which reconstructs the residual modularity independently, and does not need that premise. There is no logical problem here: a theorem stated as $\clz A \land B \Rightarrow C$ may be proved using only $\clz B$.

\subsection{Five-dimension audit summary and result}

\begin{description}

\item[Statement fidelity.] The target theorem promises the existence of a positive squarefree conductor-supported level carrying the residual modularity needed downstream, and the inspected proof constructs such a level. The use of \code{IsConductorLevel} carries the naming qualification already identified in Case~I, but the statement is faithful to the weaker conductor-supported meaning actually used throughout the development.

\item[Assumption fidelity.] No hidden modularity assumption was found inside \code{modularRepOfConductorLevel}; the proof reconstructs the needed modularity through the 3--5 argument. At the next interface, however, \code{level_lowering_to_two} retains a public \code{IsModular} premise that the inspected proof does not use. This is the case's explicit assumption-fidelity observation.

\item[Definitional fidelity.] Inspection found no migration of the omitted modularity dependency into \code{FreyPackage} or another definition. The relevant level predicate has the conductor-supported semantics described in Case~I rather than secretly encoding full modularity.

\item[Bridge fidelity.] The final conversion from full modularity to \code{ModularRepOfLevel} is transparent: exact Fourier-coefficient and Frobenius-trace equalities at the relevant good primes are weakened to congruences modulo a maximal ideal above $\clz p$. The residual interface therefore comes from stronger data rather than being assumed.

\item[Use fidelity.] \code{level_lowering_to_two} consumes the constructed residual modularity and does not rely on its extra public modularity premise. The inspected use therefore remains within the actual target contract, while exposing an unnecessarily strong higher-level interface.

\end{description}

\noindent The primary audit classified the underlying construction as \textbf{N/R} and the higher-level interface as \textbf{A, severity~1}; it treated the mismatch between the public and proof-used dependency structures as architectural accretion rather than material semantic divergence.

\section{Case study V: Final assembly}\label{sec:case5}

The third prospectively selected case was the endpoint \code{FreyPackage.no_frey_package}. Its proof is strikingly small:

\begin{zed}
  \operatorname{Wiles\_Frey}(P)(\operatorname{Mazur\_Frey}(P)).
\end{zed}

\noindent The question is whether those two results expose the advertised mathematical spine or merely conceal a weaker contradiction.

The inspected source supported the advertised spine. \code{Wiles_Frey} proves the negation of irreducibility of the Frey mod-$\clz p$ representation. Assuming irreducibility, it calls \code{level_lowering_to_two}, obtaining a cusp form:

\begin{zed}
  f \in S_2(\Gamma_0(2))
  \qquad
  \text{with} \qquad f \ne 0.
\end{zed}

\noindent It then applies \code{ModularForm.S2_Gamma0_2_eq_zero} to $\clz f$, yielding $\clz f = 0$, and derives the contradiction. The final theorem supplies the opposite proposition using \code{Mazur_Frey P}. The final argument follows this explicit chain:

\begin{zed}
  \begin{aligned}
    \text{Frey package}
    & \longrightarrow \text{Mazur irreducibility} \longrightarrow \text{level lowering} \\
    & \longrightarrow \exists f \in S_2(\Gamma_0(2)).\; f \ne 0 \\
    & \longrightarrow S_2(\Gamma_0(2)) = 0 \longrightarrow \bot.
  \end{aligned}
\end{zed}

\noindent No opaque intermediate predicate is inserted between level lowering and the final contradiction. The only architectural feature identified in this final-assembly path is the unused \code{frey_isModular P} argument passed to \code{level_lowering_to_two}.

\subsection{Five-dimension audit summary and result}

\begin{description}

\item[Statement fidelity.] \code{no_frey_package} proves the advertised impossibility result rather than a weaker auxiliary contradiction. The endpoint is obtained by combining the two opposing irreducibility results exactly as its one-line proof indicates.

\item[Assumption fidelity.] The contradiction depends on the Frey-package hypotheses propagated through \code{Mazur_Frey} and \code{Wiles_Frey}. The only inspected surplus assumption on this path is the already-recorded \code{frey_isModular P} argument to \code{level_lowering_to_two}; it is not a new final-assembly dependency.

\item[Definitional fidelity.] No new opaque definition is introduced at the endpoint to encode the desired contradiction. The mathematical content remains exposed through irreducibility, level lowering, a nonzero level-2 cusp form, and the vanishing of $\clz S_2(\Gamma_0(2))$.

\item[Bridge fidelity.] The inspected chain from irreducibility to level lowering, then to a nonzero $\clz f \in S_2(\Gamma_0(2))$, and finally to contradiction through \code{ModularForm.S2_Gamma0_2_eq_zero} is explicit. We found no representation bridge that changes the proposition needed at the endpoint.

\item[Use fidelity.] The final theorem applies \code{Wiles_Frey P} to the proposition supplied by \code{Mazur_Frey P}; the two interfaces match directly.

\end{description}

\noindent The primary audit therefore classified the final assembly \textbf{N, severity~0}, with the severity-1 interface issue already recorded in Case~IV rather than counted again at the endpoint.

\section{Pilot findings}\label{sec:pilot-findings}

Stage~I has two internal phases. Audits~1--2 were exploratory and helped develop the audit method; Audits~3--5 were then selected prospectively and assessed after the protocol had been frozen. The case studies above recast the surviving evidence in the five-dimension vocabulary introduced in Section~\ref{sec:audit-methodology}; this presentation makes explicit which dimension each observation concerns, but it does not retroactively alter the frozen historical classifications. Across all five pilot slices, the primary audit assigned no case severity $\clz \ge 2$. The evidential role of this stage is therefore methodological rather than statistical: it shows how the instrument was developed and then applied prospectively at three additional proof-path locations. Because all five targets were purposively selected, the pilot is not a probability-based sample and does not support a repository-wide prevalence claim.

\begin{table}[htbp]
  \centering
  \small
  \renewcommand{\arraystretch}{1.15}
  
  \begin{tabular}{
    P{0.17\textwidth}
    P{0.29\textwidth}
    P{0.43\textwidth}
    }
    \toprule
    
    \textbf{Audit}
    & \textbf{Target}
    & \textbf{Primary-audit finding} \\

    \midrule

    1. & Ribet/odd-prime level lowering
    & Frozen slice annotation \textbf{N/R/S; severity~1}: no material mismatch identified; naming, representational, and statement/intended-meaning observations noted in the inspected slice. \\
    2 & \code{RouteAReversePinBadOnlySeam}
    & R/1: branch-specific proof-routing abstraction with an unused premise. \\
    3 & Modularity lifting
    & N/0: explicit assumptions, exact-conductor conclusion, and substantive patching machinery. \\
    4 & \code{modularRepOfConductorLevel}
    & N/R at target; higher interface retains an A/1 modularity premise unused in the inspected proof. \\
    5 & \code{no_frey_package}
    & N/0: final contradiction consumes Mazur irreducibility, level lowering, and $\clz S_2(\Gamma_0(2)) = 0$. \\

    \bottomrule

  \end{tabular}
  \caption{Summary of the five audited slices. Audits 3--5 were prospectively selected after the protocol was frozen.}
  \label{tab:fiveaudits}
\end{table}

A recurring pilot observation was \emph{architectural accretion}: specialised predicates, branch-specific wrappers, opaque machine-oriented terminology, and theorem interfaces that retain assumptions no longer needed by their proofs. In these pilot slices, the primary audit treated such structures as obscuring dependency structure without assigning any pilot case severity~2 or higher. Treating every unusual architectural object as semantic divergence would overstate the evidence, while ignoring such accretion could miss an assurance and maintainability concern that warrants separate evaluation. This is the first distinction summarised in Table~\ref{tab:distinctions}: architectural accretion is not, by itself, semantic divergence.

\section{Frozen 40-anchor-declaration extension}\label{sec:extension}

Stage~II holds the primary rubric fixed and broadens coverage beyond the purposive pilot. Its purpose is to test whether the audit applies across a wider range of repository topics without changing the instrument; it is not a prevalence study. A local run of the archived scanner produced 29,507 top-level Lean theorem declarations after applying its pilot-exclusion rule. These declarations form the scanner population, not a single positive-probability sampling frame: the procedure first classified them into ten named heuristic strata or an unmatched \code{other} pool. Selecting an anchor creates an audit case centred on that declaration, whose semantic assessment may then inspect additional definitions, dependencies, bridges, and consumers.\footnote{The scanner searched \code{Theorems/*.lean} for top-level \code{theorem} declarations and excluded the five pilot anchors before reporting 29,507 matches. Anthropic's announcement separately states that Claude produced computer-verifiable proofs of about 30,300 theorems during the campaign and used about 29,500 in the final proof. At the same time, the repository README says that the released HTML contains a page for each of 29,511 theorems. These figures arise from different pipelines and filters and are not treated here as competing estimates of one denominator. In particular, 29,507 is the sampler's post-exclusion, \texttt{regex}-defined scanner population, not a count of every theorem proved during the campaign or every released theorem page. Nor did every scanned declaration have positive inclusion probability in the realised design: \code{other} declarations could enter only through the shortage fallback, which was not activated. We therefore report the scanner population and audit-target counts separately rather than presenting their ratio as a coverage percentage.} The frozen procedure selected four declarations from each of the ten named strata. No stratum was undersupplied in this realised run, so the fallback pool, including \code{other}, was not sampled. The sampler used a fixed seed and excluded the five pilot anchors. We did not resample declarations whose mathematical role differed from the heuristic category the name-based sampler placed them.

The 40 extension cases were classified as follows:

\begin{zed}
  \boxed{
    \begin{array}{lr}
      \text{N, severity~0} & 33\\
      \text{severity~1} & 7\\
      \text{severity }\ge 2 & 0\\ \hline
      \text{total} & 40
    \end{array}
  }
\end{zed}

\noindent Thus, 33 of the 40 extension cases (82.5\%) were classified N/0, and under the frozen primary rubric no extension case was assigned severity~2 or above. This unweighted percentage describes the frozen sample. Each named stratum contributes four cases, so the summary gives equal weight to the ten named strata regardless of their sizes within the scanner population; the unmatched \code{other} pool contributes none. We do not report it as a repository-wide prevalence estimate. Because entry into the named strata depends on name/path cues, the extension also cannot support a repository-wide claim about semantic legibility: recognisable naming may itself affect selection into the directly sampled domain.

Under the frozen primary rubric, the seven severity-1 cases were Audits 10, 12, 23, 24, 25, 38, and 40. Their findings were heterogeneous: Audit 12 retained an absolute-irreducibility premise for the residual representation that its proof did not require; Audit 23 used a concrete uniform cardinality bound under a name suggesting an asymptotic \code{IsBigO} formulation; Audits 24 and 25 exposed development-history terminology after the mathematical content had become more abstract; and Audits 10, 38, and 40 used opaque or machine-serialised names that impaired auditability. The primary audit did not classify those naming or interface observations as weakening the formal result. Audit~12 is later reassessed as A/2 in Section~\ref{sec:case12-calibration}, so its severity-1 label here records the frozen primary judgement rather than a consensus that the finding is minor.

Table~\ref{tab:extension-dimensions} re-expresses these seven historical severity-1 observations using the five-dimension terminology introduced above. Reinterpreting the historical labels using the five-dimension framework changes how the extension result should be read. One case, Audit~12, has an unambiguous semantic locus in assumption fidelity. In particular, the historical R/P field mixed semantic, representational, provenance, and auditability observations, so not every severity-1 case has a semantic-fidelity locus in the prospective instrument.

{\small
  \renewcommand{\arraystretch}{1.12}

  \begin{longtable}{
    R{0.07\textwidth}
    P{0.11\textwidth}
    P{0.28\textwidth}
    P{0.43\textwidth}
  }

    \caption{Five-dimension reading of the seven historical severity-1 extension cases. ``No semantic locus established'' means that the retained evidence supports an auxiliary legibility or provenance observation without establishing a mismatch in statement, assumption, definitional, bridge, or use fidelity. Frozen labels are unchanged.}
    \label{tab:extension-dimensions}\\

    \toprule

    \textbf{Audit}
    & \textbf{Frozen label}
    & \textbf{Five-dimension reading}
    & \textbf{Interpretation} \\

    \midrule

    \endfirsthead

    \toprule

    \textbf{Audit}
    & \textbf{Frozen label}
    & \textbf{Five-dimension reading}
    & \textbf{Interpretation} \\

    \midrule

    \endhead

    10 & R/P/1
    & Auxiliary legibility/provenance; no semantic locus established
    & Opaque machine-oriented naming impaired reconstruction, but the inspected statement and use did not establish a fidelity mismatch. \\

    12 & A/1
    & Assumption fidelity; use evidence is corroborating
    & An absolute-irreducibility premise is unused by the proof although downstream callers establish it. The later Claude reassessment raises the same finding to severity~2. \\

    23 & R/1
    & Statement--name/interface boundary
    & The declaration proves a concrete uniform cardinality bound under a name suggesting an asymptotic \code{IsBigO} result. The primary audit treated this as a representational/interface issue rather than a weakening of the proved result. \\

    24 & R/P/1
    & Auxiliary provenance/legibility; no semantic locus established
    & Development-history terminology remains visible after the mathematical content has become more abstract. \\

    25 & R/P/1
    & Auxiliary provenance/legibility; no semantic locus established
    & Historical Ribet/snake-lemma terminology obscures a generic kernel/cokernel transfer theorem. Fuller later reassessed the case as N/0. \\

    38 & R/P/1
    & Auxiliary legibility; no semantic locus established
    & A long machine-serialised name makes the interface difficult to read, while fuller proof and consumer evidence support the orbital-integral/winding-datum identity literally used downstream. The later reassessment classified the case N/0. \\

    40 & R/P/1
    & Auxiliary provenance/legibility; no semantic locus established
    & The provenance-specific \code{sixU_pin} interface obscures its role, but the inspected obligations establish the group-law ingredients the consumer uses. \\

    \bottomrule

  \end{longtable}
}

Reinterpreting the historical labels under the five-dimension framework changes the headline count: the seven severity-1 labels should not be read as seven semantic-fidelity failures. They are seven nonzero observations under a historical coding scheme that mixed semantic findings with auxiliary assurance concerns; Table~\ref{tab:extension-dimensions} records the resulting distinctions.

Among the 40 extension cases, none received a \textbf{D} or \textbf{S} tag in its frozen class field. This should not be confused with the five-case pilot: Audit~1's frozen slice annotation \textbf{N/R/S; severity~1} does contain an \textbf{S} observation. Under the historical scheme, \textbf{D} or \textbf{S} identified the locus or kind of an observation; neither tag by itself implied material semantic divergence.

The N/0 cases also included substantive Taylor--Wiles constructions, finite-level Galois factorisation, cyclotomic-determinant bridges, formal $\clz O_D$-module descent, a rapid-decay argument for an analytically continued Eisenstein family, valuation identities under finite conorm, and categorical descent data. In the inspected consumers, the primary audit found uses consistent with the recorded contracts. Thus the N/0 sample was not confined to trivial wrappers.

The extension therefore reinforces a second distinction in Table~\ref{tab:distinctions}: semantic classification and semantic legibility can vary independently. Some N/0 and low-severity cases were still difficult for humans to reconstruct because of names, wrappers, retained assumptions, and proof-routing interfaces.

Stages~I and II together constitute the 45-case primary audit. Under its frozen classifications, no case received severity~2 or higher. This is the study's primary empirical coverage result. This does not imply that semantic divergence is absent from the repository, nor that longitudinal theory drift did not occur during construction. Within the audited cases, the primary workflow did not identify a material mismatch between the inspected formal statements, assumptions, bridges, and uses and their recorded semantic contracts. Stage~III, reported next, asks a different question: whether selected classifications remain stable across secondary model-assisted workflows. It therefore calibrates the rubric rather than enlarging the primary audit sample.

\section{Classification-blinded, contract-shared challenge-set reassessments}\label{sec:reassessment}

Stage~III reuses ten Stage~II cases to test calibration and classification consistency; it does not enlarge the repository sample. The set was deliberately enriched: all seven nonzero-severity extension cases (Audits 10, 12, 23, 24, 25, 38, and 40) plus three N/0 controls (Audits 19, 32, and 44). The archive records the controls only as ``substantive N/0 controls'', so we treat their selection as purposive rather than random. Agreement rates therefore describe these ten cases and may depend on the control choice.

We froze the primary classifications before any secondary reassessment. Claude first worked in a fresh context without the primary labels or answer key. It received the frozen semantic contracts, declarations, selected proof material, and downstream consumers. The initial Claude evidence packet proved incomplete for use fidelity and for Audits~19 and 38; a frozen supplement supplied fuller proof bodies for those two cases and genuine external consumers for all ten, while preserving existing judgements unless the new evidence contradicted an earlier factual premise.

Because Claude is produced by Anthropic, whose released development is being audited, we subsequently added a cross-provider reassessment using Google Gemini. Gemini received neither the primary labels nor Claude's classifications. It used the same five semantic dimensions and severity scale, the same ten cases, and the final case evidence, but assessed each case in a separate, fresh context to avoid large-attachment delivery failures. We excluded an initial multi-case Gemini pilot after the response explicitly showed incomplete evidence ingestion and later ungrounded consumer claims. In the reported case-isolated run, evidence-delivery failures for Audits~19 and 38 triggered operational reruns; after their N/0 class/severity judgements were frozen, a narrow follow-up supplied the genuine external consumer to complete use fidelity. These delivery corrections were triggered by missing evidence, not by disagreement with the primary or Claude labels. Because Claude assessed all ten cases within a single context whereas Gemini assessed each case in a separate context, some Claude--Gemini disagreement may reflect cross-case anchoring or other context effects rather than model- or provider-specific calibration alone. The excluded pilot, rerun protocol, final outputs, and follow-ups are preserved in the cross-provider addendum described in Section~\ref{sec:data-materials}.

Thus, \emph{classification-blinded} means blinded to earlier classifications, not independent reconstruction of the intended mathematics. Both secondary workflows shared the recorded semantic contracts and supplied evidence, so agreement remains conditional on that framing and could preserve a shared interpretive error. Gemini removes the specific organisational-provider coupling between the audited Anthropic artefact and the Claude reassessor, but Stage~III remains an author-supervised calibration study rather than independent external validation.

Table~\ref{tab:interrater} reports the final case classifications. The primary column preserves historical multi-label fields such as R/P rather than recoding them retrospectively.

\begin{table}[htbp]
  \centering
  \small

  \begin{tabular}{@{}rccc@{}}

    \toprule

    \textbf{Audit} & \textbf{Primary} & \textbf{Claude} & \textbf{Gemini} \\

    \midrule

    10 & R/P, 1 & P, 1 & N, 0 \\
    12 & A, 1 & A, 2 & A, 1 \\
    19 & N, 0 & N, 0 & N, 0 \\
    23 & R, 1 & R, 1 & N, 0 \\
    24 & R/P, 1 & P, 1 & N, 0 \\
    25 & R/P, 1 & N, 0 & N, 0 \\
    32 & N, 0 & N, 0 & N, 0 \\
    38 & R/P, 1 & N, 0 & N, 0 \\
    40 & R/P, 1 & R, 1 & N, 0 \\
    44 & N, 0 & N, 0 & N, 0 \\

    \bottomrule

  \end{tabular}

  \caption{Classification-blinded reassessment of the enriched ten-case challenge set. Gemini is the later case-isolated cross-provider reassessment; neither secondary workflow saw the earlier classification labels.}
  \label{tab:interrater}
\end{table}

The pairwise and three-way agreement counts are shown in Table~\ref{tab:threeway-agreement}. Exact-label measures use the historical class fields literally; they therefore partly measure instability in a coding scheme that mixed semantic findings with auxiliary representation/provenance observations.

\begin{table}[htbp]
  \centering
  \small

  \begin{tabular}{@{}lcccc@{}}

    \toprule

    \textbf{Measure} & \textbf{P--C} & \textbf{P--G} & \textbf{C--G} & \textbf{Three-way} \\

    \midrule

    Exact severity & 7/10 & 4/10 & 5/10 & 3/10 \\
    Severity-2 threshold & 9/10 & 10/10 & 9/10 & 9/10 \\
    Exact class field & 5/10 & 4/10 & 6/10 & 4/10 \\
    Exact class + severity & 4/10 & 4/10 & 5/10 & 3/10 \\

    \bottomrule

  \end{tabular}
  \caption{Agreement counts for Primary (P), Claude (C), and Gemini (G). The severity-2 threshold compares severity below~2 with severity at least~2.}
  \label{tab:threeway-agreement}
\end{table}

The threshold result is the most stable: the primary workflow and Gemini agree in all ten cases, Claude and Gemini in nine, and all three workflows in nine. Audit~12 is the sole three-way threshold split. No primary or Gemini case reaches severity~2; Claude alone rates Audit~12 at severity~2. No workflow identifies severity~3 or~4. This still supplies no sensitivity estimate, because the challenge set contains no independently fixed material-positive case.

Below that threshold, the variation is structured, but it cannot be attributed uniquely to the model or provider because the two secondary workflows also differed in context structure. Table~\ref{tab:reassessment-decomposition} separates the two calibration issues exposed by the three workflows.

\begin{table}[htbp]
  \centering
  \small

  \begin{tabular}{@{}p{0.21\linewidth}p{0.12\linewidth}p{0.27\linewidth}p{0.31\linewidth}@{}}

    \toprule

    \textbf{Calibration issue} & \textbf{Cases} & \textbf{Shared evidence} & \textbf{Classification pattern} \\

    \midrule

    Materiality threshold & 12 & All three identify the same unused absolute-irreducibility premise and no downstream-use discrepancy & Primary A/1; Gemini A/1; Claude A/2 \\
    Semantic versus auxiliary boundary & 10, 23, 24, 25, 38, 40 & No material semantic mismatch established in the supplied statement/proof/use evidence & Primary severity~1 on all six; Claude severity~1 on 10, 23, 24, 40 and N/0 on 25, 38; Gemini N/0 on all six \\
    Exact three-way N/0 & 19, 32, 44 & Statement, assumptions, bridges, and inspected use support the recorded contract & N/0 in all three workflows \\

    \bottomrule

  \end{tabular}
  \caption{Interpretive decomposition of the cross-model and cross-provider reassessments.}
  \label{tab:reassessment-decomposition}
\end{table}

With only ten purposively selected cases, one classification change moves a rate by ten percentage points. We therefore report raw counts and descriptive percentages without confidence intervals, hypothesis tests, or Cohen's $\clz \kappa$: those summaries would imply a sampling model the challenge set does not have.

\subsection{Calibration revealed by Audit 12}\label{sec:case12-calibration}

Audit~12 is the only disagreement at the severity-2 boundary. All three workflows found the same source-level fact: \code{CuspForm.isFlatAt_of_point_of_not_dvd_of_residual_isAbsolutelyIrreducible} accepts an absolute-irreducibility premise that its proof discards. All placed the issue in assumption fidelity, and the supplied downstream consumers establish and pass the premise, so no downstream consequence was demonstrated. The disagreement is solely about \emph{materiality}: the frozen primary audit and Gemini recorded A/1, whereas Claude recorded A/2 because absolute irreducibility is central to the theorem's advertised dependency.

The cross-provider result means that Audit~12 should be treated as a genuine calibration boundary rather than as a settled correction to the frozen scale. A prospective instrument should therefore record the evidence used to judge materiality: whether the premise is a substantive mathematical qualifier, how strongly independent contract-forming evidence presents it as load-bearing, whether its non-use materially changes the theorem's advertised dependency, and whether inspected consumers expose any consequence. A theorem name may contribute evidence but should not determine severity by itself. This makes the A/1--A/2 decision explicit without privileging one model's judgement as ground truth.

\subsection{Retrospective sensitivity analysis of an alternative materiality rule}\label{sec:sensitivity}

Because we froze the severity scale after exploratory Audits~1--2 and before prospective Audits~3--45, we had not independently calibrated the Audit-12 boundary. We therefore retain the earlier narrow robustness check as a \emph{counterfactual rule perturbation}: if the more stringent materiality rule represented by Claude's A/2 judgement were applied, with cases, source snapshot, recorded interpretations, and all other rules held fixed, would any other known finding cross severity~2? This is not a second audit and does not revise the frozen labels.

The counterfactual requires three jointly supported conditions for an unused premise to reach severity~2: it is a substantive mathematical qualifier; contract-forming evidence makes it central to the attributed dependency; and its non-use materially enlarges the declaration beyond that contract. The same principle applies to representations and bridges: severity~2 requires a material weakening of the attributed notion relevant to inspected use.

We screened the other 44 frozen cases only for \emph{documented} findings capable of meeting that criterion. We did not reopen sampling, construct new semantic contracts, search for new discrepancies, or reinterpret auxiliary legibility/provenance observations. Two known unused-premise cases remain negative controls. The bad-reduction premise in \code{RouteAReversePinBadOnlySeam} is branch-routing machinery whose non-use does not alter the canonical-model congruence. The modularity premise in the higher \code{level_lowering_to_two} interface is inherited strengthening because the proof reconstructs the needed residual modularity internally. No other retained finding met the counterfactual promotion conditions.

This result is necessarily limited: complete contemporaneous $\clz M, L, H, C, U$ worksheets do not survive for every extension case, so absence of a documented trigger is weaker than a fresh blinded reassessment. The check tests the robustness of the \emph{known} primary findings, not sensitivity to discrepancies the original workflow may have missed. Under the counterfactual rule, Audit~12 alone would move from A/1 to A/2; the three-way reassessment shows why that move should remain a sensitivity analysis rather than a retrospective relabelling.

\subsection{Auxiliary observations: provenance, representation, and legibility}\label{sec:provenance-legibility}

The six non-assumption severity-1 extension cases in the challenge set expose a second calibration issue. The frozen primary audit gave all six a nonzero historical label. Claude retained severity~1 for Audits~10, 23, 24, and 40 but classified Audits~25 and 38 N/0 after fuller proof and consumer evidence. Gemini classified all six N/0. The disagreement is therefore not about how severe a shared semantic mismatch is: no workflow established such a mismatch in these six cases. It is about whether representation, provenance, naming difficulty, or interface opacity should receive semantic severity at all.

The historical R/P fields conflated representational variation, provenance, auditability, and naming difficulty. The prospective instrument separates them: poor legibility does not itself establish a semantic discrepancy or provenance problem, and neither legibility nor provenance receives semantic severity unless it supports an identified mismatch in statement, assumptions, definitions, bridges, or use. Provenance observations should record a concrete obstacle to reconstructing origin or semantic lineage; machine-oriented or historically layered naming should instead be recorded as legibility/auditability evidence. Consequently, the prospective instrument has no P code and does not severity-score a purely auxiliary observation.

The cross-provider reassessment strengthens this design choice without validating it. Gemini's N/0 judgements on all six cases show that the historical severity-1 auxiliary coding is not stable across the observed secondary-workflow configurations, while the shared evidence still supports the mathematical role used downstream. Because model/provider and context structure changed together between Claude and Gemini, this result should not be interpreted as isolating a provider effect. Conversely, the agreement at the severity-2 threshold shows that this instability need not be mistaken for disagreement about consequential semantic divergence. On the final supplied consumer evidence, all three workflows found no use-fidelity discrepancy among the ten challenge cases.

\section{Related work and assurance positioning}\label{sec:related-assurance}

The closest related work differs along two useful axes: \emph{what} is being assured and \emph{when} the assurance is applied. Some approaches validate an externally supplied specification or translation; others control a theory while it is being constructed; the present study instead audits the semantic role of intermediate declarations in a completed, released development. This distinction matters because a declaration may be kernel-correct, locally plausible, and even useful downstream while still requiring an explicit argument that its assumptions, definitions, bridges, and uses support the mathematical role attributed to it.

\paragraph{Specification validation and independent assurance.}

Formal-methods work has long distinguished verification of consequences from validation of the formal requirements themselves. Rushby's certification-oriented accounts emphasise that proving a theorem about a formal specification does not establish that the specification captures the intended system, and discuss independent assurance of critical specifications~\cite{rushby1993,rushby1995}. High-assurance software standards institutionalise a related separation between construction and verification: DO-178C is the central airborne-software assurance standard, and DO-333 supplements it for formal-methods use~\cite{rtcaDO178,rtcaDO333}. The present audit inherits this basic assurance principle but changes the unit of validation. The object is not a single hand-written top-level specification; it is a machine-generated mathematical theory containing tens of thousands of intermediate declarations and interfaces. Moreover, the secondary reassessments remain calibration exercises under shared semantic contracts and evidence. Gemini removes the specific provider coupling between the audited Anthropic artefact and the Claude reassessor, but neither reassessment is the independently specified verification contemplated by certification practice.

\paragraph{Literal success versus intended meaning.}

Specification gaming and reward hacking provide a useful but bounded analogy. In those settings, an agent can satisfy a literal objective while violating the designer's intended outcome~\cite{krakovna2020,skalse2022}. Static semantic divergence is not reward hacking: Lean's kernel checks exact propositions and proof terms, rather than optimising a proxy reward. The common assurance pattern is nevertheless important. A machine-checkable success condition can be satisfied while the surrounding human interpretation is wrong. Autonomous formalisation makes the distinction unusually concrete because the agent may prove exactly the theorem it stated while a hypothesis, definition, bridge, or abstraction boundary no longer supports the mathematics that motivated the declaration.

\paragraph{Translation-time semantic fidelity.}

Amrollahi, Lopez, and Barrett address faithful autoformalisation by \emph{roundtrip verification}: formalise natural language, translate the formal object back to natural language, re-formalise it, and check equivalence between the two formal representations~\cite{amrollahi2026roundtrip}. Their revised evaluation uses 227 statutory rules across two domains (150 from the Texas Transportation Code and 77 from the Texas Parks and Wildlife Code) represented in many-sorted first-order logic, with SMT-backed equivalence checking and diagnosis-guided repair. The method provides a semantic consistency signal without requiring a ground-truth formalisation, while explicitly recognising that a shared translation error can stabilise at a semantically wrong fixed point. This complements the present audit. Roundtrip verification focuses on fidelity across a translation boundary; our audit begins from declarations already embedded in a mathematical theory and asks whether their propositions, assumptions, definitions, representation bridges, and inspected consumers support a recorded mathematical contract. Many declarations audited here have no single natural-language source statement against which we can check roundtrip equivalence.

\paragraph{Corpus-scale semantic evaluation.}

Rammal et al.'s \emph{Formalizing Mathematics at Scale} reports AutoformBot and the ATLAS library, with more than 45,000 Lean declarations generated from 26 textbooks~\cite{rammal2026scale}. Its evaluation infrastructure compares generated material with source-aligned textbook targets and records dimensions including faithfulness, proof integrity, and code quality. This provides important evidence that semantic assessment can be integrated into large-scale autoformalisation. The present study addresses a different evidential situation: a released research-level development whose intermediate theory is not organised as one independent translation target per declaration. Accordingly, the audit is deliberately case-based and dependency-aware. It reconstructs a declaration's role from its proposition, hypotheses, definitions, bridges, proof dependencies, and downstream uses and separates semantic fidelity from legibility, provenance, and architectural accretion rather than folding those concerns into a single quality score.

\paragraph{Prospective control of long-running proof agents.}

Zhang et al.'s \emph{LeanMarathon} treats target fidelity as a construction-time control problem~\cite{zhang2026leanmarathon}. Its evolving blueprint combines formal declarations, mathematical prose, and dependency information; contract-scoped agents construct, audit, prove, and repair the development, with adversarial review used to stabilise target fidelity before proof search proceeds. That is closely aligned with the prospective direction proposed in Section~\ref{sec:contract-aware}. The difference is temporal and evidential: LeanMarathon builds review into the generation process, whereas the present study has access only to a released endpoint and therefore reconstructs semantic contracts and evidence retrospectively. Our results do not evaluate LeanMarathon's harness or any comparable construction-time control mechanism.

Our own CAPRI work addresses a second prospective control problem. CAPRI combines Isabelle acceptance with an independent checker for a machine-readable \emph{edit contract}, so that a successful proof repair is accepted only if it changes authorised material~\cite{woodcock2026capri}. The companion double-tank study showed that build success can coexist with material changes to the surrounding verification task, and used contract-aware reconstruction to restore the authorised proof boundary~\cite{woodcock2026doubletank}. CAPRI therefore protects \emph{change authority and process integrity}; it does not by itself establish that an authorised declaration has the intended mathematical meaning. The present audit supplies the complementary semantic question. Section~\ref{sec:contract-aware} develops the connection by asking whether future construction workflows could protect selected semantic obligations as well as syntactic edit boundaries.

\paragraph{Position of the present study.}

The paper's intended contribution is therefore not the observation that semantic fidelity matters, nor that successful type checking is insufficient as a complete assurance argument. Those ideas are established. Rather, the study combines four elements in a completed large-scale mathematical development: (i) a retrospective, declaration-centred audit that follows semantic dependencies and consumers rather than checking only a source--target translation; (ii) an explicit separation of statement, assumption, definitional, bridge, and use fidelity from auxiliary legibility and provenance observations; (iii) a frozen primary rubric followed by classification-blinded, contract-shared cross-model and cross-provider reassessments that expose calibration boundaries in the severity scale; and (iv) a path from qualitative audit findings towards prospective, machine-checkable assurance obligations. The study provides evidence that this style of audit is feasible on sampled cases. Its sensitivity to consequential discrepancies, its reliability under independent human replication, and its comparative advantage over alternative assurance designs remain open empirical questions.

\section{Static semantic divergence versus longitudinal theory drift}\label{sec:static-vs-longitudinal}

The word \emph{drift} should be reserved for change over time. A released snapshot can support a different claim: that a formal object, as published, does not faithfully realise the mathematical role attributed to it. We call this \emph{static semantic divergence}. If $\clz I$ is the intended interpretation of a declaration $\clz D$ in a theory state $\clz T$, then, schematically,

\begin{zed}
  \neg\operatorname{Faithful}(\operatorname{Meaning}_{T}(D), I).
\end{zed}

\noindent This is the phenomenon the present audit can inspect directly. It requires evidence about the intended role of the published object and evidence about its actual formal meaning, but no reconstruction of how that object came to exist.

Longitudinal claims require more. Consider successive theory states

\begin{zed}
  T_0 \rightarrow T_1 \rightarrow \cdots \rightarrow T_n.
\end{zed}

\noindent First, an auditor needs justified \emph{lineage}: evidence that an object in one state is a successor of an object in the next. Let $\clz L_i \subseteq \operatorname{Decl}(T_i)\times\operatorname{Decl}(T_{i+1})$ record that relation. Name equality is neither necessary nor sufficient: declarations can be renamed, split, merged, replaced, or refactored while preserving or changing their mathematical role.

Second, an auditor needs an independently evidenced \emph{continuity obligation}. For a related pair $\clz (D_i,D_{i+1})\in L_i$, let $\clz A_i$ denote the semantic conditions that were intended to survive the transition: for example, preservation of an externally fixed specification, a particular theorem interface, an abstraction relation, or another recorded mathematical contract. The critical question is not whether the two declarations are semantically identical. Legitimate developments often strengthen conclusions, weaken assumptions, or change representations. The question is whether the transition preserves the obligations that were in force:

\begin{zed}
  \operatorname{Preserves}_{A_i}\bigl(
    \operatorname{Meaning}_{T_i}(D_i),
    \operatorname{Meaning}_{T_{i+1}}(D_{i+1})
  \bigr).
\end{zed}

\noindent We therefore use \emph{longitudinal theory drift} only when three conditions hold: the objects have justified lineage; the continuity obligation $\clz A_i$ is supported by evidence independent of the later discrepancy; and the successor fails to preserve that obligation. Schematically,

\begin{zed}
  \begin{aligned}
  \operatorname{Drift}_i(D_i,D_{i+1},A_i) \triangleq{}&
    (D_i,D_{i+1})\in L_i \\
    &\land \operatorname{InForce}(A_i) \\
    &\land \neg\operatorname{Preserves}_{A_i}\bigl(
      \operatorname{Meaning}_{T_i}(D_i),
      \operatorname{Meaning}_{T_{i+1}}(D_{i+1})
    \bigr).
  \end{aligned}
\end{zed}

\noindent Here $\clz \operatorname{InForce}(A_i)$ is an evidential condition, not a Lean predicate supplied by the released development: the obligation should ideally have been fixed before the transition or recorded contemporaneously in a specification, contract, review record, or change policy. Likewise, $\clz \operatorname{Preserves}_{A_i}$ is schematic. It denotes preservation of the material semantic properties protected by $\clz A_i$, not syntactic equality and not a mechanised relation implemented by this study.

This gives a clean three-way distinction. \emph{Static divergence} is a mismatch visible within one state. \emph{Authorised semantic evolution} is a documented change in meaning that either preserves the obligations already in force or accompanies an explicit revision, discharge, or waiver of those obligations. \emph{Drift} is an unauthorised failure to preserve an obligation that was demonstrably intended to persist. A retrospective obligation invented after observing a difference may still be useful for sensitivity analysis, but it cannot by itself establish historical drift.

The public FLT release supports the first kind of analysis, not the third. Direct evidence of longitudinal drift would require historical theory states, justified object lineage, and contemporaneous evidence of the obligations intended to persist. Relevant material could include autonomous-agent checkpoints, intermediate Prove2Me theory states, dependency-graph revisions, theorem specifications through time, rejected or superseded definitions, and other semantic provenance records. We did not identify publicly available history at sufficient resolution for the present audit. Longitudinal drift therefore remains a motivating risk rather than an empirical finding.

This distinction also gives a design requirement for future autonomous-formalisation systems: \emph{the evolution of the theory should itself be auditable}. Section~\ref{sec:contract-aware} develops one prospective approach in which selected continuity obligations are paired with explicit, policy-governed evidence requirements.

\section{Towards contract-aware autonomous formalisation}\label{sec:contract-aware}

The audit motivates a candidate extension to process-oriented assurance for autonomous theory construction. CAPRI separates prover acceptance from an independent check of what an agent was authorised to change, and the double-tank study shows why that distinction matters when build success coexists with changes to the surrounding verification task~\cite{woodcock2026capri,woodcock2026doubletank}. The proposal here generalises that contract-aware idea from \emph{edit authority} to selected \emph{semantic assurance obligations}: mathematical relationships or change policies that should remain in force as the theory evolves. We avoid calling these obligations ``anchors'', because that term already denotes the sampled declarations around which the empirical audit cases are organised. The aim is not to mechanise semantic interpretation itself, but to make selected consequences of an agreed interpretation explicit enough that subsequent transitions can be checked against them.

The resulting acceptance decision has four logically distinct layers. A successor theory should (i) build successfully, (ii) respect the process contract governing authorised edits, (iii) preserve every semantic obligation that remains in force or provide evidence of an authorised revision, and (iv) provide checkable evidence for semantic change claims introduced by the transition. Schematically,

\begin{zed}
  \begin{aligned}
    \operatorname{Accept}(T_i,T_{i+1},C,S_i,E)\triangleq{}
    & \operatorname{Build}(T_{i+1}) \\
    & \land \operatorname{Conforms}(T_i,T_{i+1},C) \\
    & \land \operatorname{ContinuityOK}(T_i,T_{i+1},S_i,E) \\
    & \land \operatorname{ChangeClaimsDischarged}(T_i,T_{i+1},E).
  \end{aligned}
\end{zed}

\noindent Here $\clz C$ is the edit/process contract, $\clz S_i$ is the finite set of semantic assurance obligations evidenced as being in force before the transition, and $\clz E$ is the evidence package produced for the transition. The last two conjuncts play different roles. $\clz \operatorname{ContinuityOK}$ protects obligations inherited from the previous theory state; $\clz \operatorname{ChangeClaimsDischarged}$ requires the proposed change to carry the evidence demanded for any semantic claims it introduces.

To connect this directly with Section~\ref{sec:static-vs-longitudinal}, continuity can be expressed schematically as

\begin{zed}
  \begin{aligned}
    \operatorname{ContinuityOK}(T_i,T_{i+1},S_i,E)
    \triangleq
    \forall s\in S_i.\;&
      \operatorname{Preserved}(T_i,T_{i+1},s,E) \\
      &\lor\; \operatorname{AuthorisedRevision}(s,T_i,T_{i+1},E).
  \end{aligned}
\end{zed}

\noindent Each obligation $\clz s$ should identify at least the relevant object or interface lineage, the property to be protected, the evidence required to show preservation, and the authority required to revise or discharge it. Thus $\clz \operatorname{Preserved}$ is an evidence-bearing judgement, not merely a comparison of theorem text. This deliberately permits authorised semantic evolution. A representation may change, a theorem may be strengthened, or an old obligation may be discharged or replaced, provided that the transition either supplies the required preservation evidence or carries independently reviewable evidence that the obligation was intentionally revised. In a stricter regime, $\clz \operatorname{AuthorisedRevision}$ can simply be disallowed. As in Section~\ref{sec:static-vs-longitudinal}, preservation is obligation-specific rather than a demand for syntactic equality.

The fourth conjunct concerns claims generated by the change. Let $\clz \operatorname{Claims}(T_i,T_{i+1})$ denote the semantic change claims that policy requires the transition to justify. Then

\begin{zed}
  \operatorname{ChangeClaimsDischarged}(T_i,T_{i+1},E)
  \triangleq
  \forall q\in\operatorname{Claims}(T_i,T_{i+1}).\;
    \operatorname{Discharged}(q,E).
\end{zed}

\noindent A claim might state, for example, that an old and a new representation are connected by a specified abstraction relation, that a mathematical landmark remains derivable through a new interface, that a premise can be removed without changing the remaining assumptions and conclusion, or that a newly introduced abstraction boundary has the required provenance record. The discharge mechanism is claim-specific. It may be a kernel-checked theorem, a syntactic contract check, a provenance record, or an explicit human approval required by policy. Thus discharge does not mean that every semantic judgement has been reduced to theorem proving; it means that every change claim carries the kind of evidence its predeclared policy requires.

This distinction is important for hypothesis roles. The audit identified premises unused in inspected proof terms, but proof-term occurrence does not test mathematical necessity: an occurring premise may be avoidable, while a non-occurring premise may have been deliberately retained as part of a stable interface. A prospective system should therefore avoid treating ``this hypothesis is substantive'' as a purely syntactic property. Instead, it can record the premise's intended role, require a formal certificate for claims of eliminability, and require semantic review when such a certificate conflicts with the advertised dependency. The example below illustrates this division retrospectively; it does not assert that comparable role annotations were independently frozen during the present audit.

\subsection{A proposed redundancy certificate motivated by Audit 12}\label{sec:worked-anchor}

A checkable change claim can establish that a selected hypothesis is eliminable by exhibiting a proof of the same conclusion without that hypothesis. Suppose that the audited declaration $\clz d$ has the schematic form

\begin{zed}
  \Gamma, h: H \vdash_T C,
\end{zed}

\noindent where $\clz h$ does not occur free in the retained context $\clz \Gamma$ or conclusion $\clz C$. The certificate must keep those remaining assumptions and the conclusion fixed. Let $\clz T^{-d}$ denote a certificate-checking environment in which $\clz d$ and declarations depending on $\clz d$ are unavailable, while independent supporting definitions and lemmas remain available. A redundancy certificate is then a witness $\clz u^{-}$ satisfying

\begin{zed}
  \operatorname{RedundancyCertificate}_T(d,h,u^{-})
  \;\triangleq\;
  \Gamma \vdash_{T^{-d}} u^{-}:C.
\end{zed}

\noindent Excluding $\clz d$ and its dependants prevents the certificate from establishing the result circularly by reusing the declaration being examined. Operationally, an implementation could check the witness in a module or environment whose imports stop before $\clz d$ becomes available. The certificate is relative to the retained context and theory: it establishes eliminability of the selected premise, not that the conclusion is assumption-free or mathematically independent of every related condition.

A successfully checked certificate establishes a precise formal fact: the selected premise can be omitted while retaining $\clz \Gamma$ and $\clz C$. Failure to find such a certificate does not establish necessity. Conversely, occurrence of the premise in the original proof term does not establish necessity, because another proof may avoid it and an occurrence may be logically vacuous. Source-level non-use is therefore useful evidence for proposing a certificate, but it is weaker than a checked certificate of eliminability.

Audit~12 motivates this obligation. Both audits identified an absolute-irreducibility premise that was unused in the inspected proof of \code{CuspForm.isFlatAt_of_point_of_not_dvd_of_residual_isAbsolutelyIrreducible}. A corresponding certificate would prove the same flatness conclusion without that premise, preserving the remaining assumptions and the relevant definitions. The present study reports the source-based audit observation; it does not report an implemented certificate checker or a separately kernel-checked redundancy certificate for this case.

The semantic significance of certified redundancy remains a separate judgement. If the recorded contract presents the premise as central to the mathematical dependency, a certificate triggers review of that contract and of the declaration's name, documentation, and consumers. If the premise serves only to organise a stable interface, its eliminability may be harmless. In the retrospective interpretation developed in Section~\ref{sec:case12-calibration}, absolute irreducibility in Audit~12 is treated as semantically central. The bad-reduction condition in \code{RouteAReversePinBadOnlySeam} serves a branch-specific interface (Section~\ref{sec:case2}), while the unused modularity premise in \code{level_lowering_to_two} is interpreted as inherited interface strengthening (Section~\ref{sec:case4}). The redundancy certificate would establish the same formal fact in all three situations; it would not by itself distinguish their mathematical interpretations or assign a severity level.

Within the transition framework, policy could therefore require a redundancy certificate before accepting a claim that a designated premise may be removed and separately require semantic review when that removal changes an advertised dependency. The certificate discharges the formal change claim; the review determines whether to preserve, revise, or reject the surrounding semantic contract. This proposes a future autonomous theory construction, not evidence that Anthropic's construction process carried or violated such a contract. Obligations concerning continuity across historical theory states would additionally require the contemporaneous evidence discussed in Section~\ref{sec:static-vs-longitudinal}.

The resulting division of responsibility is deliberate. Kernel checking establishes derivability of certificate theorems; process contracts constrain the agent's edit authority; continuity obligations protect selected semantic commitments across versions; and claim-specific certificates justify particular semantic transformations. Human or independently specified semantic judgement still determines which obligations and review policies should exist. The purpose of contract-aware autonomous formalisation is therefore not to replace semantic review but to ensure that once a semantic commitment has been made explicit, later autonomous changes cannot silently bypass the evidence required to preserve or revise it.

\section{Implications and limitations}\label{sec:implications}

The empirical study sharpens two aspects of audit design. First, once a semantic locus has been identified, severity still requires an explicit materiality judgement; Audit~12 is the clearest example. Second, naming, provenance, representation, and architectural complexity may make a declaration difficult to audit without themselves constituting semantic mismatch. Those observations should therefore be recorded separately from semantic severity unless they support a fidelity finding.

The prospective architecture of Section~\ref{sec:contract-aware} should be read in the same spirit: it is a testable engineering proposal motivated by the audit, not an intervention validated by this retrospective study.

\subsection{Practical implications for autonomous formalisation}

Section~\ref{sec:contract-aware} develops the prospective mechanism; the practical implications here are deliberately narrower. First, semantic audits should preserve the contract, evidence packet, five-dimension assessment, findings, and final rationale together, because source code alone does not reconstruct the original judgement. Second, apply the continuity and change obligations proposed there selectively to semantically load-bearing interfaces rather than uniformly across the theory. Third, claim-specific machine-checkable evidence should support, not replace, explicit semantic review.

\subsection{Limits to generalisation}

The extension deliberately broadened topical coverage rather than supporting population inference. Its 40 anchors were drawn by equal quota from ten heuristic name/path strata, while declarations placed in the unmatched \code{other} pool did not enter the realised sample. This creates possible selection-on-legibility bias and means that the unweighted case summaries do not estimate a repository-wide discrepancy rate. Within each case, the stopping rule also selects which dependencies and consumers are inspected rather than exhausting them.

Stage~III is more purposive still: it contains all seven nonzero extension cases plus three N/0 controls selected by an unrecorded rule. Both secondary reassessments reuse that same challenge set, so their agreement statistics describe those ten cases and should not be read as estimates for either the extension or the repository.

\subsection{Limits to validation and reproducibility}

The absence of a known-positive benchmark is the principal validation limitation. Neither the primary audit nor Stage~III contains a case independently established in advance to exhibit material semantic divergence, and no controlled semantic faults were seeded. The present data therefore cannot estimate sensitivity, specificity, or false-negative rate.

Stage~III also shares the semantic contracts and selected evidence of the primary workflow. The Gemini reassessment addresses the specific organisational-provider coupling between Claude and the audited Anthropic artefact, but shared framing may still preserve a shared interpretive error. Claude used one multi-case context, whereas Gemini used separate case-isolated contexts, so their disagreement cannot be causally attributed to the model or provider alone. The case-isolated Gemini reruns also show that evidence delivery is itself an operational threat to model-assisted audit. Independent reliability still requires blinded assessors who formulate and test semantic contracts under a prespecified protocol rather than receiving the same contract framing.

Replay is partial rather than complete. Frozen case identities and labels, detailed challenge-set materials, pilot traces, and selected scripts are preserved, but the Python runtime for the seeded draw was not recorded, and complete contemporaneous five-dimension worksheets survive for only part of the extension. A fresh source-based reassessment of an incompletely documented case is therefore a new semantic judgement, not a deterministic replay of the original one.

The provenance result has a similarly narrow interpretation. None of the 45 target proof modules appears in Anthropic's published attribution list, but this does not exclude transitive dependence, unattributed reuse, Mathlib, or other inherited human-written infrastructure.

\subsection{Limits to historical and legibility claims}

The released snapshot supports judgements about final meanings, not reconstruction of the autonomous construction trajectory. Without intermediate states and contemporaneous continuity obligations, the study cannot determine whether concepts drifted and were later repaired. Semantic legibility is also used here as an explanatory category rather than a measured outcome; statistical comparison of legibility would require a separate study with prespecified human-auditor tasks or metrics.

\subsection{Validation programme and next empirical steps}

Future work should proceed in four stages. First, validate the audit instrument against negative controls and independently fixed material-positive controls, including seeded semantic mutations and, where possible, naturally occurring cases adjudicated by Lean-proficient mathematicians. Then measure both contract-conditioned and end-to-end inter-auditor reliability with blinded human and AI assessors.

Second, estimate prevalence only under an eligibility frame in which every target unit has known positive inclusion probability, with prespecified estimators and retained sampling weights. A comparative arm using the human-designed Imperial FLT structure could test whether autonomous and human-led developments differ in fidelity or legibility.

Third, evaluate the contract-aware proposal prospectively by comparing matched autonomous-formalisation runs with and without process contracts, semantic assurance obligations, and change-claim evidence. Relevant outcomes include missed discrepancies, false alarms, review effort, maintenance cost, and whether obligations merely displace complexity.

Fourth, where historical construction states are available, test longitudinal continuity using explicit object lineage and contemporaneous evidence of which semantic obligations were intended to persist. Retrospectively proposed obligations may support sensitivity analysis but cannot by themselves establish historical drift.

These stages move from applicability to validated reliability, population estimation, intervention efficacy, and finally longitudinal assurance. The present paper addresses the first stage and supplies conditional cross-model and cross-provider calibration evidence; the known-positive and independent-contract tests needed for validated reliability remain future work.

\section{Data and materials availability}\label{sec:data-materials}

The principal supplementary research archive accompanying this submission is \code{semantic_fidelity_reproducibility_v21.zip}, with SHA-256 digest \code{363eb799115974164a93c064b817d25ac44cfe97f2506ba3c31664a10edc8e69}. The later cross-provider extension is preserved separately as \code{semantic_fidelity_cross_provider_addendum_v1.zip}, with SHA-256 digest \code{e0494c9dcae5231f39e0ccb4d0a9cef2f1012f5b417177a930866be191679e30}. Both archives are deposited in a single Zenodo record, DOI: \code{10.5281/zenodo.22808952}. The audited Anthropic source remains available in its public repository at commit \code{aa2d8b34}; neither archive redistributes that third-party source. The deposited materials are best understood collectively as an \emph{inspection and replay archive}, not as a complete executable replication package for every semantic judgement. Table~\ref{tab:archive-scope} states what the retained materials do and do not support.

{\small
  \renewcommand{\arraystretch}{1.12}

  \begin{longtable}{
    P{0.24\textwidth}
    P{0.34\textwidth}
    P{0.32\textwidth}
    }
    
    \caption{Scope of the supplementary archive. ``Supports'' identifies the strongest claim directly warranted by the retained material; the final column records the corresponding limitation.}
\label{tab:archive-scope}\\

    \toprule

    \textbf{Retained material}
    & \textbf{Supports}
    & \textbf{Does not by itself support} \\

    \midrule

    \endfirsthead

    \toprule

    \textbf{Retained material}
    & \textbf{Supports}
    & \textbf{Does not by itself support} \\

    \midrule

    \endhead

    Frozen identities and primary-audit labels for all 45 cases
    & Exact recovery of case membership and the reported frozen primary outcomes
    & Reconstruction of the complete contemporaneous reasoning path for every extension case \\
    
    Historical sampling script, terminology-corrected copy, seed, and frozen 40-target list
    & Inspection of the historical selection algorithm and a replay check against the specified repository snapshot
    & A guarantee that a fresh run must reproduce the historical pseudorandom sequence, because the original Python runtime version was not recorded \\
    
    Attribution-list checking script and TSV output
    & Reproduction of the reported check against Anthropic's published \code{ATTRIBUTION.md}
    & Independent generation-provenance claims, transitive provenance, or exclusion of unattributed reuse \\
    
    Claude reassessment protocol, evidence packets, initial report, supplementary evidence, and final supplement report
    & Inspection of the inputs supplied to the classification-blinded reassessment and the reported Claude outputs
    & Independent human replication, organisational independence, or validation of the shared semantic contracts as ground truth \\
    
    Gemini cross-provider addendum: excluded failed pilot, case-isolated rerun protocol, final outputs, and Audits~19/38 use-fidelity follow-ups
    & Inspection of the operational rerun, the reported cross-provider classifications, and the evidence-delivery corrections
    & Model-build-specific replication, independent reconstruction of semantic contracts, or an inference unaffected by the author-designed delivery repair \\
    
    Pilot traceability record and repository-search commands
    & Recovery of the principal source locations and formal evidence used in the five detailed pilot analyses
    & Mechanical reproduction of the semantic classifications or historical stopping decisions \\
    
    \bottomrule

  \end{longtable}
}

The principal archive also contains a README recording the audited commit, replay and source-location commands, the unrecorded Python-runtime caveat, the scope of the retained primary-audit records, and the narrower interpretation of historical ``independent'' and ``provenance'' labels preserved in frozen materials. The cross-provider addendum separately records the failed Gemini pilot and the evidence-delivery repairs used for the reported case-isolated reassessment. Some files retain the historical ``first-auditor'' and ``second-auditor'' terminology described earlier in the paper. Table~\ref{tab:archive-scope} summarises the limits of exact recovery and replay; in particular, complete contemporaneous primary-audit $\clz M, L, H, C, U$ worksheets and stopping notes survive only partially across the extension.

\section{Use of AI systems and human responsibility}\label{sec:ai-use}

We used AI systems in five distinct roles, each with a different evidential status.

\begin{enumerate}

\item OpenAI's ChatGPT assisted the iterative development of the audit protocol, including candidate semantic questions, classification distinctions, severity criteria, and ways of inspecting Lean evidence. The author determined the study design, decided when the primary rubric was frozen, and approved the methodological refinements reported later as retrospective or prospective proposals.

\item ChatGPT assisted the \emph{primary audit} itself by helping navigate source material, explore definitions and uses, formulate candidate interpretations, and test possible classifications. It was therefore part of the primary author--model workflow, not an independent assessor. The author inspected the formal evidence, determined the semantic contract for each case, decided when the stopping rule was met, and made the final decision on every frozen primary classification and its interpretation. Where a source-level claim was material to an audit judgement, the claim was checked against the released Lean sources or locally run repository analyses rather than accepted solely from model output.

\item Anthropic's Claude and Google's Gemini had substantive secondary-assessment roles only in Stage~III (Section~\ref{sec:reassessment}). Claude received shared semantic contracts and selected evidence with the primary labels withheld. Gemini later reassessed the same ten cases in case-isolated contexts with both primary and Claude labels withheld; its final run used the archived delivery-repair protocol after an initial multi-case attachment failure. The secondary classifications are reported as calibration evidence and do not overwrite the frozen primary labels. The author prepared the comparisons, provided supplementary evidence where the protocol allowed, and interpreted the resulting agreements and disagreements.

\item ChatGPT assisted with analysis and utility scripts, including code used to inspect, sample, or summarise repository material. The author executed such scripts locally where required and inspected their outputs. The archival limitations described in Sections~\ref{sec:reproducibility} and~\ref{sec:data-materials} therefore still apply: AI assistance in writing code does not make an incompletely recorded historical computation exactly replayable.

\item AI systems provided drafting and editorial assistance. We used ChatGPT to help restructure, clarify, and copy-edit the manuscript, and Claude also provided some editorial assistance. Gemini's role was confined to the reported cross-provider reassessment. These later editorial passes did not retroactively change the frozen primary case identities or labels; we explicitly identify any post-hoc recalibration, sensitivity analysis, or proposed replacement instrument.

\end{enumerate}

\noindent We did not record identifiers for the exact service-side ChatGPT, Claude, or Gemini model builds used during the study and cannot reconstruct them retrospectively. The retained Claude materials and Gemini cross-provider addendum permit inspection of those reassessments, but the primary ChatGPT interaction history is not a mechanically reproducible audit trace. Consequently, we do not claim model-build-specific replication.

The author directed the study and remains responsible for the methodology, source interpretation, frozen classifications, statistical and methodological claims, and manuscript writing. No AI system is an author.

\section{Conclusion}\label{sec:conclusion}

This study shows how to audit semantic fidelity explicitly in a large machine-checked development. The five-dimension protocol made it possible to distinguish genuine semantic questions from difficulties caused by naming, interfaces, representation, provenance, or proof architecture. The secondary-model evidence sharpens two calibration problems: Audit~12 remains a genuine materiality-boundary case, with primary and Gemini at A/1 but Claude at A/2, while Gemini's N/0 judgements on the six historical representation/provenance severity-1 cases show that auxiliary severity coding is unstable across the observed secondary-workflow configurations.

The broader assurance picture is therefore layered:

\begin{center}
  \boxed{
    \begin{tabular}{c}
      \text{Does the theorem follow?}\\
      \text{--- kernel checking ---}\\[2mm]
      \text{Does the formal theory mean what we intend?}\\
      \text{--- semantic-fidelity assurance ---}\\[2mm]
      \text{Can human auditors recover its role and dependency structure?}\\
      \text{--- semantic-legibility assurance ---}\\[2mm]
      \text{Where did its formal objects come from, and how did they change?}\\
      \text{--- provenance and longitudinal-continuity assurance ---}
    \end{tabular}
  }
\end{center}

\noindent Kernel checking addresses the first question; this paper develops a candidate method for the second and identifies evidence needed for the remaining two. Its immediate next step is validation against known positive and negative cases with independently blinded assessors. Only after that should the method be used for repository-level estimation or evaluated as part of a prospective contract-aware assurance regime. The contribution is therefore an auditable methodology, a first case study of its use, and a concrete validation agenda, not yet a validated assurance layer for autonomous formalisation.

\appendix

\section{Traceability record and frozen empirical materials}\label{app:reproduction}

\small

This appendix is a traceability record, not a claim that every semantic judgement can be mechanically reproduced. It is intentionally based on declaration names and repository searches rather than fragile source line numbers. The commands assume a checkout of the audited Anthropic repository snapshot, commit \code{aa2d8b34}. They recover source locations and formal evidence; they do not rebuild the repository, rerun kernel verification, reconstruct missing contemporaneous worksheets, or deterministically regenerate the primary semantic classifications. The principal archive preserves the frozen case identities and labels and, for the challenge set, detailed evidence and Claude-reassessment outputs; the cross-provider addendum preserves the Gemini delivery protocol, excluded pilot, final outputs, and follow-ups. For the extension, complete contemporaneous primary $\clz M, L, H, C, U$ worksheets and stopping notes survive only in part. A reader can therefore inspect the frozen record and perform a fresh reassessment from the cited source evidence, but that reassessment should be reported as new judgement rather than as a replay of an unavailable historical reasoning trace. The five pilot traces are followed by the frozen 40-anchor-declaration extension sample and its frozen case labels.

The shell command blocks are intended to be run in that checkout. The theorem and proof blocks are schematic, ASCII-normalised illustrations, not compilable Lean source. They omit parameters and use readable substitutes such as \code{exists}, \code{not}, and \code{<f, hf>}. Exact declarations and proof terms must be taken from the referenced repository files. These excerpts explain the observations; they are not independently checked certificates.

\subsection{Establishing the audited snapshot and proof-path claims}

The snapshot and high-level proof route can be recovered with:

{ \color{MidnightBlue}
\begin{verbatim}
git rev-parse HEAD
git log -1 --oneline
grep -n -E 'Ribet|level.lower|level_lower|lowering' PROOF-PATH.md
tail -35 PROOF-PATH.md
\end{verbatim}
}

\noindent We also inspected the public Git history exposed by the released artefact with \code{git log --follow} on selected definition files. These checks did not expose the intermediate autonomous-construction states needed for a longitudinal analysis, so we treat the public release as an endpoint snapshot for this audit. The present study therefore does not claim to observe longitudinal drift directly.

\subsection{Direct attribution-list check for the 45 target proof modules}

Anthropic's attribution file records files containing material from the Imperial FLT and \texttt{flt-regular} developments. To test whether any audited declaration was located in a directly attributed proof file, we compared the 45 corresponding \code{P2M/Sol/S_*} modules against that list. The result was uniform: all 45 were \code{UNLISTED_DIRECT}. This label means only that the corresponding proof module was not listed in Anthropic's published attribution record for the two named upstream projects; it does not mean the module contains no directly inherited or adapted material.

The check was performed by the script \code{check_audit45_provenance.sh}, which emits one TSV row per audit target with the fields \code{audit}, \code{declaration}, \code{proof_file}, \code{direct_provenance}, and \code{attribution_row}. The field name \code{direct_provenance} is retained from the frozen artefact; operationally, it records attribution-list status rather than independently established provenance. Before testing \code{ATTRIBUTION.md}, the archived check verifies that the expected proof module exists and aborts if it cannot be resolved. The observed summary was:

{ \color{MidnightBlue}
\begin{verbatim}
45 / 45 audited target proof modules: UNLISTED_DIRECT
0 / 45 audited target proof modules: directly attributed upstream
\end{verbatim}
}

\noindent This is a file-level attribution-list result only. It does not establish absence of unattributed copying or adaptation within an unlisted module, and it does not exclude transitive dependence on attributed definitions, imported theorems, Mathlib, or other human-written infrastructure. It should therefore not be read as a claim that the target proofs were generated independently or without upstream mathematical support.

\subsection{Audit 1: Ribet-style odd-prime level lowering}

The anchor and its principal semantic dependencies can be located with:

{ \color{MidnightBlue}
\begin{verbatim}
git grep -n 'level_lowering_odd_prime_of_conductorLevel' -- \
  Definitions Theorems P2M/Sol
git grep -n 'def IsConductorLevel' -- Definitions
git grep -n 'def ModularRepOfLevel' -- Definitions
git grep -n 'def GaloisRepUnramifiedAt' -- Definitions
git grep -n 'def EigenformResidualAttachmentAt' -- Definitions
git grep -n 'isResiduallyModularOfLevel_div_of_isUnramifiedAt_sqf' -- \
  Theorems P2M/Sol
\end{verbatim}
}

The public odd-prime theorem has the semantic shape:

{ \color{MidnightBlue}
\begin{verbatim}
theorem FreyPackage.level_lowering_odd_prime_of_conductorLevel
  (P : FreyPackage) {N q : N}
  ...
  (hqN : q | N)
  (hirr : GaloisRepIsIrreducible ... P.freyCurve P.p)
  (hmod : P.ModularRepOfLevel N)
  (hunr : P.GaloisRepUnramifiedAt q) :
  exists M, M | N /\ not (q | M) /\ P.ModularRepOfLevel M
\end{verbatim}
}

\noindent Here and below, long universe parameters and routine type information are elided in the appendix excerpts only; the source declarations remain authoritative. The audit then followed the conversion from \code{ModularRepOfLevel} to residual modularity, the squarefree level-lowering theorem, and the conversion back. The key finding was that \code{IsConductorLevel} denotes a positive squarefree conductor-\emph{supported} level rather than equality with a conductor, while the proof path uses that weaker meaning consistently.

\subsection{Audit 2: \texttt{RouteAReversePinBadOnlySeam}}

The proof-routing interface and its immediate consumer can be found with:

{ \color{MidnightBlue}
\begin{verbatim}
git grep -n 'RouteAReversePinBadOnlySeam' -- Definitions Theorems P2M/Sol
git grep -n 'routeAReversePinBadOnlySeam_of_eigenformResidualAttachment' -- \
  Theorems P2M/Sol
git grep -n 'modularRepOfLevelNewAtPinned_of_newAt' -- Theorems P2M/Sol
\end{verbatim}
}

The establishing proof reduces directly to the stronger canonical-model congruence theorem. In schematic form:

{ \color{MidnightBlue}
\begin{verbatim}
theorem ...routeAReversePinBadOnlySeam_of_eigenformResidualAttachment ... := by
  ... canonicalModelCongruence_of_eigenformResidualAttachment ...
\end{verbatim}
}

\noindent The premise asserting that the witness model is bad at the selected prime is unused in this establishing proof. Inspection of \code{modularRepOfLevelNewAtPinned_of_newAt} explains why: its consumer first splits on whether the witness model is good at the prime, and invokes the ``BadOnlySeam'' interface precisely in the bad branch. This is the principal empirical basis for the category \emph{proof-routing interface} used in the paper.

\subsection{Audit 3: modularity lifting}

The prospectively selected modularity-lifting anchor is recovered with:

{ \color{MidnightBlue}
\begin{verbatim}
git grep -n \
  'modularityLiftingAtConductor_threeFive_of_level_of_not_sq_dvd_of_not_cube_dvd' \
  -- Theorems P2M/Sol Definitions
git grep -n 'Mlc1IsModularModelOfExactConductorLevel' -- \
  Definitions Theorems P2M/Sol
git grep -n 'isModularModelOfExactConductorLevel_of_odd_prime' -- \
  Theorems P2M/Sol
\end{verbatim}
}

Its public contract requires $\clz p \in \{ 3, 5 \}$, a semistable integral model with nonzero discriminant, irreducibility mod $\clz p$, residual modularity at $\clz M_0$, $\clz p^2\nmid M_0$, and the stated cube-divisibility side condition. The conclusion is \code{Mlc1IsModularModelOfExactConductorLevel W}. The wrapper dispatches the $\clz p = 3$ and $\clz p = 5$ cases to the odd-prime theorem rather than weakening the conclusion. The audit also followed the latter theorem far enough to establish that deformation-ring/Hecke/patching machinery is used before modularity is transported to the conductor level. No semantic discrepancy was recorded.

\subsection{Audit 4: construction of a conductor-supported modular level}

The relevant wrapper, proof, and higher-level interface can be inspected with:

{ \color{MidnightBlue}
\begin{verbatim}
git grep -n '^theorem FreyPackage.modularRepOfConductorLevel' -- \
  Theorems P2M/Sol
grep -n 'modularRepOfConductorLevel' \
  P2M/Sol/S_FreyPackage_modularRepOfConductorLevel.lean
git grep -n 'level_lowering_to_two' -- Theorems P2M/Sol
git grep -n 'IsModular.*level_lowering\|level_lowering.*IsModular' -- \
  Theorems P2M/Sol
\end{verbatim}
}

\noindent (The private identifier contains a Unicode subscript in the source; the broader search above is based on the stable public-name stem instead.) The public theorem has the following schematic form:

{ \color{MidnightBlue}
\begin{verbatim}
theorem FreyPackage.modularRepOfConductorLevel (P : FreyPackage) :
  exists N : N, P.IsConductorLevel N /\ P.ModularRepOfLevel N
\end{verbatim}
}

\noindent It has no \code{IsModular} premise. The substantive private proof calls the 3--5 modularity argument on \code{P.freyCurveInt}, extracts an eigenform, chooses a maximal ideal above $\clz p$, and weakens equality of the relevant coefficients to the congruence required by \code{ModularRepOfLevel}. The unused premise occurs instead in the higher interface, shown schematically:

{ \color{MidnightBlue}
\begin{verbatim}
theorem FreyPackage.level_lowering_to_two
  (P : FreyPackage) (hmod : P.freyCurve.IsModular)
  (hirr : GaloisRepIsIrreducible ... P.freyCurve P.p) :
  exists f : CuspForm (CongruenceSubgroup.Gamma0 2) 2, f != 0
\end{verbatim}
}

\noindent Its proof obtains the conductor-supported residual modularity independently, so \code{hmod} is not needed for that derivation. This is the concrete severity-1 assumption/interface discrepancy reported in Case IV.

\subsection{Audit 5: final assembly}

The endpoint is located and inspected with:

{ \color{MidnightBlue}
\begin{verbatim}
git grep -n '^theorem FreyPackage.no_frey_package' -- Theorems P2M/Sol
grep -n 'Mazur_Frey\|Wiles_Frey' \
  P2M/Sol/S_FreyPackage_no_frey_package.lean
grep -n -A20 -B5 'theorem Wiles_Frey\|theorem solution' \
  P2M/Sol/S_FreyPackage_no_frey_package.lean
\end{verbatim}
}

\noindent The decisive proof structure can be displayed schematically:

{ \color{MidnightBlue}
\begin{verbatim}
theorem Wiles_Frey (P : FreyPackage) :
    not (GaloisRepIsIrreducible ... P.freyCurve P.p) := fun hirr =>
  let <f, hf> := level_lowering_to_two P (frey_isModular P) hirr
  hf (ModularForm.S2_Gamma0_2_eq_zero f)

 theorem solution (P : FreyPackage) : False :=
  FreyPackage.Wiles_Frey P (FreyPackage.Mazur_Frey P)
\end{verbatim}
}

\noindent The angle-bracket notation above is schematic; the Lean source uses its standard Unicode tuple syntax. The inspected source shows that the final contradiction consumes Mazur irreducibility, level lowering to a nonzero level-2 cusp form, and the theorem that every such cusp form is zero. The unused \code{frey_isModular P} argument is the already-recorded interface issue from Audit 4; the primary audit recorded no additional semantic discrepancy at the endpoint.

\subsection{Audit record and stopping rule}

For each case, the inspection procedure does not attempt to ``follow every dependency''. It follows the frozen stopping rule used in the study: inspect enough definitions and proof dependencies to test the provisional semantic contract against the exact formal statement, representation bridges, substantive assumptions, and immediate downstream use; then stop once the inspected evidence supports a status of no discrepancy identified, discrepancy identified, or unresolved for each dimension reached by the historical procedure.

Evidence already used to formulate the provisional contract is not, by that fact alone, independent confirmation. Prospective replications should record contract-forming and contract-testing evidence separately. The procedure does not thereby establish the contract as ground truth; rather, it limits exploratory tracing prompted by unusual machine-oriented names.

The frozen rule did not fix a dependency depth or prescribe how to select among multiple possible bridge paths or consumers. Where detailed evidence records survive, they identify the definitions, proof dependencies, and consumers inspected, along with the reasons for stopping, but we did not retain complete primary worksheets for every extension case. The historical stopping decisions therefore cannot be replayed as a deterministic traversal policy. Future replications should add the stopping record described in Section~\ref{sec:audit-methodology}: assign an explicit status to all five fidelity dimensions, justify every \emph{not applicable} decision, treat inadequate evidence as unresolved rather than inapplicable, cite the supporting evidence, and record the selection rule where several plausible consumers or bridge paths are available. The stopping judgement remains interpretive, so another assessor may still reach a different classification even with the same source searches.

\subsection{Frozen 40-anchor-declaration extension sample}

The seeded-pseudorandom stratified extension used fixed seed \code{20260906}. The exact historical sampler is archived in \code{audit_sample_40_original.py}; \code{audit_sample_40.py} differs only in descriptive wording and status text, not executable sampling logic. Because the original Python runtime version was not recorded, the archived frozen target list, rather than a fresh rerun alone, is the authoritative record of the realised sample. The 40 declarations below are reported in audit order. We omit their heuristic sampling strata from the table because those strata served sampling rather than semantic classification; we determined each declaration's audited mathematical role and its use sites.

\begin{longtable}{
  @{}
  R{0.06\textwidth}
  P{0.72\textwidth}
  P{0.14\textwidth}
  @{}
}

  \toprule

  \textbf{Audit}
  & \textbf{Lean declaration}
  & \textbf{Frozen case label} \\

  \midrule

  \endfirsthead

  \toprule

  \textbf{Audit}
  & \textbf{Lean declaration}
  & \textbf{Frozen case label} \\

  \midrule

  \endhead

  6 & \code{fermatLastTheoremEleven} & N/0 \\
  7 & \code{FreyPackage.Mazur_Frey} & N/0 \\
  8 & \code{FreyPackage.fermatLastTheoremFor_of_five_le} & N/0 \\
  9 & \code{FLT.fermatLastTheorem} & N/0 \\
  10 & \code{ModularCurve.jZeroNeronTorsionSheaf_device_v5} & R/P/1 \\
  11 & \code{ModularCurve.exists_nsmul_eq_zero_and_exists_eq_frobeniusDegeneracyPair_torsion_qExpFunctionFieldC_of_ne} & N/0 \\
  12 & \code{CuspForm.isFlatAt_of_point_of_not_dvd_of_residual_isAbsolutelyIrreducible} & A/1 \\
  13 & \code{W54.jZeroPPowTorsion_frobeniusQuadratic} & N/0 \\
  14 & \code{ModularCurve.FullLevel.exists_centred_of_isRational_of_isProper_twoChartIntegralModel} & N/0 \\
  15 & \code{ModularCurve.finrankAlong_heckeBetaModLH} & N/0 \\
  16 & \code{ModularCurve.FullLevel.qExpand_mem_laurentBaseChange_xHFunctionField_levelH_mul_of_mem} & N/0 \\
  17 & \code{ModularCurve.XOneP.exists_valuationSubring_algEquiv_fractionRing_tensorProduct_of_curveModel_fst_twoChartModel_x1_mul} & N/0 \\
  18 & \code{CuspForm.HeckeGaloisRepDatum.exists_pi_eq_and_isOrdinaryAt_of_comp_pi_eq} & N/0 \\
  19 & \code{CuspForm.TWLevel.exists_algHom_deformationRing_moduleEnd_ML_of_not_isFlatAt_strictOrdinary} & N/0 \\
  20 & \code{CuspForm.sum_range_slash_heckeDiagMatrix_heckeDiagMatrix_conj_eq} & N/0 \\
  21 & \code{HeckeTreeWalk.cast_walkCount_zero_add_sum_mul_pow_sub_pow_eq_centralBinom_mul_pow} & N/0 \\
  22 & \code{RibetIrr.exists_dickson_eval_eq_of_span_ne_top} & N/0 \\
  23 & \code{RibetIrr.card_primes_apLarge_isBigO} & R/1 \\
  24 & \code{GoodReductionJacobian.RelativeGroupLaw.dualNumber_eq_comp_of_ker_ribetMatrix} & R/P/1 \\
  25 & \code{RibetLevelLowering.gramSnake_ker_and_coker_transfer} & R/P/1 \\
  26 & \code{TwoChartCech.GrothendieckComplex.nonempty_of_isLocalRing} & N/0 \\
  27 & \code{Module.Flat.projective_ker_baseChange_of_isLocalizationAway_of_ker_baseChange_le_range} & N/0 \\
  28 & \code{LocalGL2.exists_whittakerFunctional_ne_zero_of_isSmoothRep_of_unipotentGL2_apply_ne} & N/0 \\
  29 & \code{AutomorphicForm.exists_ne_and_normString_diagUnits2_eq_toTensorGL_and_norm_eq_pow_inertiaDeg_mul_of_ramificationIdx_eq_one_of_prime} & N/0 \\
  30 & \code{GaloisRep.multiplicativeTypeNat_reductionKernel_inf_of_finiteFlatHopf_of_admissibleChain} & N/0 \\
  31 & \code{WeierstrassCurve.galoisRepModuleEnd_factorsThroughFiniteLevel} & N/0 \\
  32 & \code{WeierstrassCurve.apply_eq_pow_det_galoisRep_of_pow_eq_one} & N/0 \\
  33 & \code{ValuationSubring.not_mem_and_inv_not_mem_of_dominates_of_residuallyAlgebraic_of_forall_isUnit_polynomialEval2} & N/0 \\
  34 & \code{CerednikDrinfeld.QM.IsFineModuli.exists_isFineModuli_finite_etale_of_isUnit} & N/0 \\
  35 & \code{CerednikDrinfeld.not_isCusp_fuchsianGroup_of_forall_isUnit} & N/0 \\
  36 & \code{GoodReductionJacobian.RelativeGroupLaw.exists_isFrameOn_topDifferentials_forall_topFormMap_mul_eq} & N/0 \\
  37 & \code{CerednikDrinfeld.FormalODModule.exists_map_pullbackFst_eq_and_isIso_map_pullbackSnd_of_isIso} & N/0 \\
  38 & \code{AutomorphicForm.sum_slotFamilyCoeff_mul_sum_mul_integral_orbital_eq_sum_prod_mul_windingDatum_coeff_of_forall_coeff_eq_of_smul_eq_map_partAt_of_ne_one_unweighted} & R/P/1 \\
  39 & \code{M4aHerbrand.Bridge.valued_finiteConorm_apply_and_finprod_pow_eq} & N/0 \\
  40 & \code{WeierstrassProjModel.relativeGroupLaw_nonempty_of_addMorphism_sixU_pin} & R/P/1 \\
  41 & \code{AutomorphicForm.norm_sub_constantTerm_le_mul_rpow_neg_of_axis_continuation_family} & N/0 \\
  42 & \code{AlgebraicCurve.RegularProlongation.sum_ord_eq_ord_residue_of_residue_integralClosure_surjective} & N/0 \\
  43 & \code{AlgebraicCurve.RegularProlongation.mul_min_ord_residue_le_of_monic} & N/0 \\
  44 & \code{AlgebraicGeometry.DescentCharacter.existsUnique_isBaseScalar_of_isInvertible_of_bijective} & N/0 \\
  45 & \code{AlgebraicGeometry.Scheme.Modules.exists_descentData_obj_eq_of_cocycle_of_free_of_split} & N/0 \\

  \bottomrule

\end{longtable}

The seven nonzero-severity extension cases in the frozen primary audit are Audits 10, 12, 23, 24, 25, 38, and 40. No audit case in that primary-audit extension was assigned severity~2, 3, or 4. In the later challenge-set reassessments, Claude rated Audit~12 A/2 and Audits~25 and 38 N/0; Gemini rated Audit~12 A/1 and the other nine cases N/0. These secondary judgements do not retroactively alter the frozen primary-audit table.

\bibliographystyle{ACM-Reference-Format}
\bibliography{auditing_semantic_fidelity_autonomous_formalisation_v67}

\end{document}